\documentclass{article}

\usepackage{microtype}
\usepackage{graphicx}
\usepackage{booktabs}
\usepackage{hyperref}

\usepackage[preprint]{icml2027}
\makeatletter
\renewcommand{\ICML@preprint}{\textit{Preprint.}}
\makeatother
\hypersetup{pdfsubject={}}

\usepackage{amsmath}
\usepackage{amssymb}
\usepackage{tikz}
\definecolor{specOurs}{HTML}{0F9ED5}\definecolor{specOursF}{HTML}{CAEEFB}
\makeatletter
\newcommand{\oursrow}{\noalign{{\color{specOursF!70}\hrule\@height\ht\@arstrutbox\@depth\dp\@arstrutbox}%
    \vskip-\ht\@arstrutbox\vskip-\dp\@arstrutbox}}
\makeatother

\newcommand{\tablefont}{\fontsize{8}{9.5}\selectfont}

\icmltitlerunning{Strongly Language-Centric Causal World Models}

\begin{document}

\twocolumn[
  \icmltitle{Strongly Language-Centric Causal World Models}

  \begin{icmlauthorlist}
    \icmlauthor{Shengqu Cai}{stanford}
    \icmlauthor{Jiuhai Chen}{ifm}
    \icmlauthor{Zhiyang Xu}{ifm}
    \icmlauthor{Hansheng Chen}{stanford}
    \icmlauthor{Boyang Deng}{stanford}
    \icmlauthor{Ceyuan Yang}{cuhk}
    \icmlauthor{Zhengzhong Liu}{ifm}
    \icmlauthor{Lvmin Zhang}{stanford}
    \icmlauthor{Maneesh Agrawala}{stanford}
    \icmlauthor{Leonidas Guibas}{stanford}
    \icmlauthor{Gordon Wetzstein}{stanford}
  \end{icmlauthorlist}

  \vspace{0.25em}
  \centerline{\url{https://primecai.github.io/lcwm/}}
  \vspace{0.25em}

  \icmlaffiliation{stanford}{Stanford University}
  \icmlaffiliation{ifm}{Institute of Foundation Models, MBZUAI}
  \icmlaffiliation{cuhk}{CUHK}
  \icmlcorrespondingauthor{Shengqu Cai}{shengqu@stanford.edu}

  \icmlkeywords{World Models, Video Generation, Language Models, Machine Learning}

  \vskip\dimexpr 0.3in-0.5em-\baselineskip\relax
]

\printAffiliationsAndNotice{\raggedright}

\begin{abstract}
\looseness=-1 \hyphenpenalty=150
World models predict how a scene progresses given actions, instructions, or goals.  Much of this progression can be effectively modeled in text, yet today's video world models mostly use language as a shallow prompt or a plan written once per clip.  We define language centricity along two dimensions: language granularity, measured by text tokens per frame and text update frequency, and language integration, how closely the language model and video generator work together.  Arguing that language is a more effective way than pixels for a world model to handle cause and effect, we push language centricity along both dimensions: every few frames, a language model generates the next dense state, a fine-grained description that tries to capture as much as possible, and a flow-matching video generator acts only as a renderer for whatever the text leaves out.  The two share attention over the interleaved history and are trained jointly, narrowing the information gap between text and video.  We evaluate on the two central challenges of world models, rollout stability (drifting) and memory, and find that this strongly language-centric design greatly improves both.
\end{abstract}

\section{Introduction}
\label{sec:introduction}

\looseness=-1
Joint text--image models, which generate and edit images within interleaved text--image sequences, have become popular and widely adopted \citep{zhou2024transfusion,deng2025bagel,openai2025gpt4oimage,google2025geminiflashimage,diao2026sensenova}.  Image and video generators trained without a text objective also lean ever more heavily on language: their text encoders have grown from CLIP \citep{radford2021clip,rombach2022sdmodelcard,balaji2022ediffi,esser2024scaling} and T5 \citep{raffel2020t5,saharia2022photorealistic,chen2023pixartalpha,yang2025cogvideox,wan2025wan} to decoder-only language models (LMs) \citep{liu2024playground,kong2024hunyuanvideo,xie2024sana,zhang2025waver,hacohen2026ltx2} and vision--language models (VLMs) \citep{wu2025qwenimage,nvidia2025cosmospredict25,minimax2026h3} of up to 32B parameters, and their training annotations and prompts have grown into long, detailed descriptions \citep{brooks2024sora,polyak2024moviegen,kong2024hunyuanvideo,wan2025wan,gong2025seedream,ideogram2026ideogram4,chen2026contextscaling}.  As a result, more of the work of specifying an image or a video has shifted to language.

\definecolor{specVid}{HTML}{E07A1F}\definecolor{specImg}{HTML}{A02B93}
\DeclareRobustCommand{\specvid}{\tikz[baseline=-0.6ex]\fill[specVid] (0,0) circle (0.075cm);}
\DeclareRobustCommand{\specimg}{\tikz[baseline=-0.6ex]\fill[specImg] (-0.1cm,0)--(0,0.1cm)--(0.1cm,0)--(0,-0.1cm)--cycle;}
\DeclareRobustCommand{\specours}{\tikz[baseline=-0.6ex]{\fill[specOursF!70] (0,0) circle (0.13cm);\fill[specOurs] (0,0) circle (0.075cm);}}
\begin{figure}[!t]
\centering
\includegraphics[width=\linewidth]{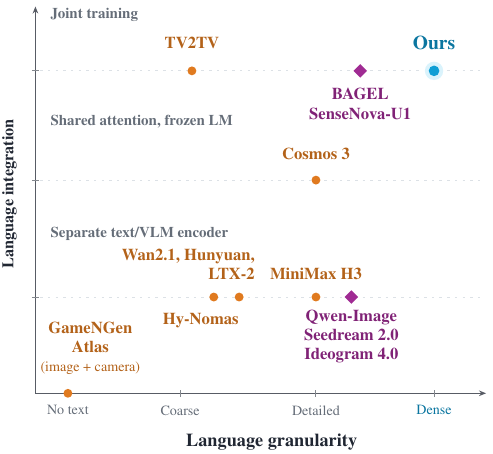}
\caption{\looseness=-1 \textbf{Language granularity and language integration in popular generation models.}
Orange dots (\specvid) mark video models, purple diamonds (\specimg) image models, and the blue dot (\specours) our model, whose jointly trained language model writes a dense state before every video chunk.}
\label{fig:language_spectrum}
\end{figure}

\looseness=-1
We bring this shift to each step of a video world model, treating rollout as a dense, fine-grained version of image editing.  Every few frames, the model edits the scene it has generated, changing what the latest actions affect and keeping the rest.  In our model, language handles cause and effect: it specifies each edit and carries the world state through the rollout, a far larger role than that of a prompt or a plan.  A language model autoregressively generates a detailed description of the next state, which we call a dense state, and a video generator (the visual expert) in the same network renders the next video chunk from this description and the interleaved history.

\looseness=-1
Handing language this role raises two open questions for world models (Fig.~\ref{fig:language_spectrum}): how much of the world their text should specify, and how closely their language model and video generator should work together.  We define language centricity along these two dimensions:
\begin{itemize}
    \item \looseness=-1 \textbf{Language granularity} is measured by text tokens per frame and text update frequency, counting once each text that describes the scene, such as a prompt, a plan, a scene state, or a dense state.  Granularity is strong when both measures are high and weak when both are low.
    \item \looseness=-1 \textbf{Language integration} is how closely the language model and the generator work together.  Integration is weak when the two work separately as stand\-alone components, connected only through their outputs, and strong when they work closely as one jointly~trained~model.
\end{itemize}
\looseness=-1
We call a world model strongly language-centric when it is strong on both dimensions, and we push language centricity along both.  A prompt or plan written once per clip brings new text every five to ten seconds of video \citep{wan2025wan,nvidia2025cosmospredict25,nvidia2026cosmos3,chen2026hynomas}, whereas our language model writes a dense state averaging up to about 190 tokens before every 0.2s video chunk of four frames, giving up to 47 text tokens per frame and five text updates per second.  Integration decides how much of this text the generator uses and how much of the generated video the language model describes in the next dense state, and we call what either part leaves unused the information gap.  Consider a Minecraft player who removes a block beside a doorway, looks away, and returns.  Redrawing the opening where it was takes both parts: the language model names the opening in a dense state the generator can use, and the generator learns to read it.  We therefore train the two together.  This joint training closes more of the information gap than keeping the language model frozen: the generator uses more of what the dense state specifies, and the language model tracks what changed and what stayed across the rollout.

\looseness=-1
We evaluate on the two central challenges of world models, rollout stability (drifting) and memory.  During rollout, errors in generated frames accumulate and the video drifts, which makes long rollouts unstable; prior work counters this drift with history noise \citep{chen2024diffusionforcing,song2025historyguided} or with distillation on the model's own rollouts \citep{huang2025selfforcing}.  We treat both stability and memory as emergent properties of language-centric models that keep everything in their context, with no external memory or distillation on their own rollouts: we test stability at zero or low history noise to measure each model's own resistance to drift, and our memory tests check whether a rollout stays consistent with its history.  These two challenges serve as our criteria for comparing designs, since they decide how long a rollout stays usable: drift breaks the picture, and lost memory makes the scene contradict what the player saw and did.  In our tests, a strongly language-centric architecture and training recipe greatly improve both stability and memory: with dense states and joint training, rollouts drift less and remember their history better.  We make three contributions.
\begin{itemize}
    \item \looseness=-1 A strongly language-centric causal world model: before every video chunk, a language model writes a dense state of the scene, and a jointly trained video generator renders the chunk from this state and the history.
    \item \looseness=-1 An evaluation of rollout stability (drifting) at zero or low history noise and of memory of a rollout's history.
    \item \looseness=-1 Comparisons with six models that each lower granularity, integration, or both, showing that dense states and joint training together improve rollout stability, recovery from artifacts, and memory, especially dynamic memory of what the player changed.
\end{itemize}
\looseness=-1

\section{Related Work}
\label{sec:related_work}

\begin{figure*}[t]
\centering
\includegraphics[width=\linewidth]{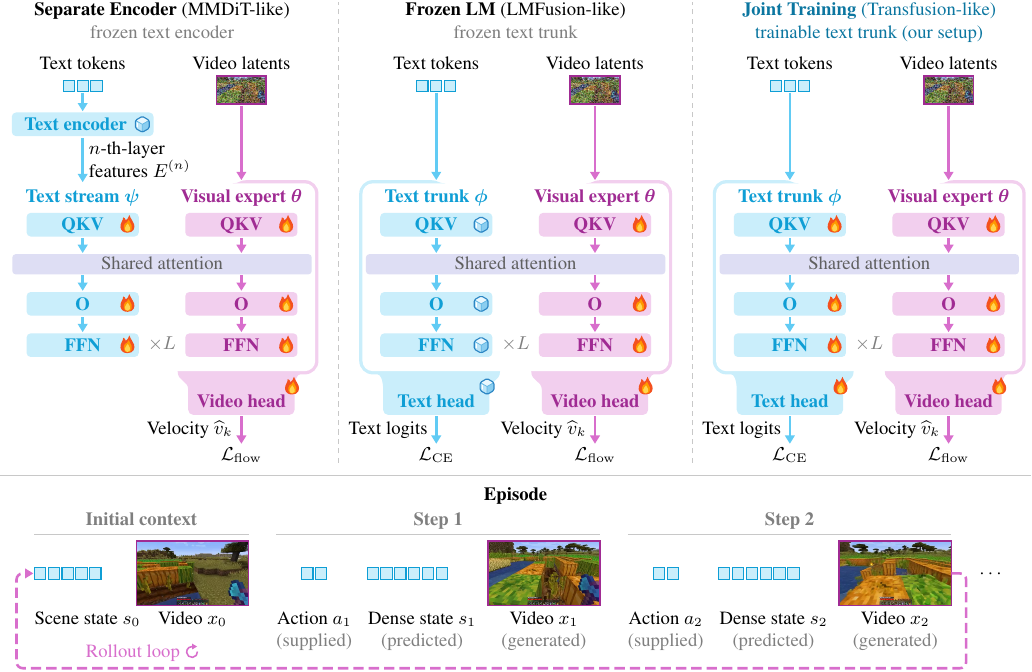}
\caption{\looseness=-1 \textbf{How the video model accesses language and which weights train.}  Top: A text route and the visual expert $\theta$ share attention at every layer in each setup (Eq.~\ref{eq:shared_attention}).  In the separate-encoder setup, resembling an MMDiT~\citep{esser2024scaling}, a frozen encoder $E$ passes its $n$-th-layer features $E^{(n)}$ to a trainable text stream $\psi$, and $\psi$ and $\theta$ train with the flow loss $\mathcal{L}_{\mathrm{flow}}$ alone.  The frozen-LM setup, resembling LMFusion~\citep{shi2025lmfusion}, keeps the text trunk $\phi$ fixed, while joint training, a Transfusion-like setup~\citep{zhou2024transfusion} used in our final model, updates it together with $\theta$.  Bottom: Each rollout step of our model takes an action $a_k$, predicts a dense state $s_k$, and generates a video chunk $x_k$.}
\label{fig:architecture}
\end{figure*}

\paragraph{Unified Multimodal Models.}
\looseness=-1
Unified models combine understanding and generation using autoregressive \citep{team2024chameleon,chen2025januspro,wang2024emu3} or hybrid autoregressive--diffusion/flow objectives \citep{xie2024showo,zhou2024transfusion,ma2024janusflow,xie2025showo2}.  Some diffuse over semantic features \citep{chen2025blip3o} or model pixels directly \citep{diao2026sensenova,liu2026tuna2}.  Beyond single images, some train on video-derived interleaved image--text sequences \citep{zheng2024doe,deng2025bagel,diao2026sensenova,gao2026dynaview}, generate language and video in one stream \citep{huang2026wanstreamer}, or reason across modalities \citep{yang2026context}.  Text instructions also drive image editing and in-context generation \citep{brooks2023instructpix2pix,deng2025bagel,liao2025mogao,wu2025omnigen2}, as well as world exploration and manipulation \citep{cui2025emu35}.  TV2TV \citep{han2025tv2tv} is the closest work.  Before each chunk, TV2TV writes an action description or game controls, while our language model predicts a dense state that describes the scene and carries the world state through the rollout.

\paragraph{Cross-Modal Adaptation.}
\looseness=-1
Visual generators draw on text encoders \citep{rombach2022sdmodelcard,saharia2022photorealistic,esser2024scaling,kong2024hunyuanvideo,wan2025wan,xie2024sana,wu2025qwenimage,minimax2026h3}, detailed captions \citep{betker2023bettercaptions,chen2026contextscaling}, and prompts and plans from language models, at the clip or shot level \citep{ajay2023compositional,polyak2024moviegen,lin2024videodirectorgpt,zhuang2024vlogger,du2024vlp,yang2025vlipp,yang2025cogvideox,xue2025phyt2v,zhao2025drivedreamer2,cheng2026videoasanswer,wei2026univideo,nvidia2026cosmos3,lin2026regen}.  Cross-modal architectures connect generators layerwise to frozen language models \citep{liu2024playground,shi2025lmfusion}, share attention across modality-specific parameters \citep{lin2024moma,liang2024mixture}, jointly optimize understanding and generation \citep{diao2026sensenova}, or condition generation on frozen planners \citep{xing2026wanweaver}.  Robotics work likewise adapts visual generators \citep{du2023unipi,black2023susie,cheang2024gr2,li2025uva,ye2026dreamzero,zhang2026imagewam} and vision--language models \citep{physicalintelligence2025pi05,black2024pi0,driess2025knowledge} to control, and studies reasoning and memory \citep{yang2026wla,torne2026mem,chen2026rmbench}.  Other work evaluates multimodal transfer \citep{tong2026beyond,han2026physics,shi2026realunify,zou2025unimmmu} and how text conditioning and signal frequency shape denoising \citep{balaji2022ediffi,fan2026spectralforcing}.  LMFusion \citep{shi2025lmfusion} compares frozen and trained language modules in a learning-rate ablation on a text benchmark, image captioning, and single-image generation, whereas we measure how training the language model affects rollouts conditioned on their own generated history.

\begin{figure}[t]
\centering
\scriptsize
\begin{minipage}[t]{0.485\linewidth}\raggedright chunk 49, 9.8s\end{minipage}\hfill%
\begin{minipage}[t]{0.485\linewidth}\raggedright chunk 50, 10.0s\end{minipage}
\par\vspace{1.5pt}
\includegraphics[width=\linewidth]{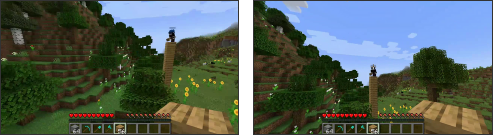}
\par\vspace{3pt}
{\footnotesize\raggedright ``The view tilts up and turns right, revealing more of the blue sky and a large oak tree on the right side. The player character on the wooden pillar shifts position within the frame as the camera angle changes. A steep, terraced hillside of dirt and grass blocks rises on the left, covered in dense green foliage and dotted with small white flowers. In the centre, a tall, narrow pillar of light-brown planks stands vertically\ldots{} To the right of the pillar, a flat grassy area \ldots{} leading to a large oak tree with a thick trunk and full canopy. \ldots{} The sky above is bright blue with scattered white clouds, indicating clear daytime weather.''\par}
\caption{\looseness=-1 \textbf{What a dense state contains.}  The annotated dense state of chunk 50 in a bot-play test episode, in the most detailed of three tiers (Tier~3), written from the ground-truth frames that close chunks 49 and 50 (top).  It opens with what changes between the two frames, then names the objects in view and their layout.}
\label{fig:dense_state_text}
\end{figure}

\paragraph{Drifting and Memory in World Models.}
\looseness=-1
Video world models learn action- or camera-conditioned rollout \citep{yang2023unisim,bruce2024genie,wu2024ivideogpt,decart2024oasis,valevski2025gamengen,guo2025mineworld,he2025matrixgame2,robbyant2026lingbotworld,worldlabs2026atlas,chen2026hynomas,hadsell2026genie4}.  Diffusion-based approaches reduce drift through history noise, sampling order, or distillation \citep{chen2024diffusionforcing,song2025historyguided,yin2024causvid,huang2025selfforcing,zhang2025framepack,cui2026selfforcingpp,liu2026rollingforcing,yang2026longlive,zhu2027longforcing}.  Some language models condition visual decoders through learned embeddings or discrete codes \citep{xiang2024pandora,huang2024owl1,pan2025,he2026semanticforcing,phizero2026}.  Explicit reasoning approaches use textual or entity states \citep{aid2024,vlwm2025,faircodegen2025cwm,stateagent2026,liu2026agenticlonglive,zhou2026statestream,pan2026pan2,fang2026donk,venturoli2027statecraft} or executable code \citep{tang2024worldcoder,dainese2024gifmcts,piriyakulkij2025poeworld,khan2026onelife,lehrach2026codeworldmodels,rodionov2026executable,li2026codeworldmodels,skoutnev2026twin}, sometimes with a visual renderer \citep{tang2025proggen,chen2026codeworldmodel,li2026recursive,zheng2026code2world,li2026generativerenderers,fang2026coder,huang2026programmable}.  Agentic systems let language models build or update a world that a video model renders \citep{yang2026oneira,zhang2026matrixgame4,chan2026stateworldmodels,wu2026fastcwm,yang2026evolvewm,zhao2026jitworld,fang2027agiworld}.  Memory mechanisms include retrieval \citep{worldgpt2024,yu2025contextasmemory}, recurrence or attention over past context \citep{child2019generating,katharopoulos2020transformers,po2025longcontext,hong2025relic,cai2026moc,xu2026remind}, and explicit scene or interaction memory \citep{wu2025spatialmemory,xiao2025worldmem,xiong2026actworld,huang2026memoryforcing,garcin2026persist,pondaven2026atlas}.  Recent benchmarks find that video world models often lose track of what leaves the view \citep{ma2026stevobench,lu2027wrbench,shin2027shellgame,zhou2027worldmembench}.  In our model, a jointly trained language model restates the scene in a dense state before every video chunk, limiting drift and keeping memory in its context.

\section{Method}
\label{sec:method}

\looseness=-1
A causal world model generates each video chunk from the context before it.  In most image and video generators, language is a prompt or a plan read once before generation, whereas in our model (Fig.~\ref{fig:architecture}), language carries the world state: before every short video chunk, a language model autoregressively writes a dense state that describes the scene in fine detail (Fig.~\ref{fig:dense_state_text}).  Our model is strongly language-centric (Sec.~\ref{sec:introduction}): its text describes most of the world before every step, so that language handles cause and effect from one chunk to the next, and its language model trains jointly with the generator, learning to read the video history and to write dense states the generator can use, which narrows the information gap in both directions.

\subsection{Interleaved Context}
\label{sec:causal_narration}

\looseness=-1
Our model keeps text and video in one interleaved context (Fig.~\ref{fig:architecture}, bottom).  Let $x_k$ be the latent tokens of a short video chunk, $a_k$ the action leading into it, $s_k$ the dense state that precedes it, and $s_0$ the scene state describing the initial scene and any task supplied before rollout.  Given the context $c_k=(s_0,x_0,a_1,s_1,x_1,\ldots,x_{k-1},a_k)$, step $k\geq 1$ factorizes as
\begin{equation}
    p(s_k,x_k\mid c_k)=p(s_k\mid c_k)\,p(x_k\mid c_k,s_k).
    \label{eq:factorization}
\end{equation}
\looseness=-1
Each annotated dense state is written only from the ground-truth frames that close chunks $k-1$ and $k$ (Fig.~\ref{fig:dense_state_text}), letting a training window start at any chunk.  A begin-of-image delimiter (BOI) closes the scene state $s_0$, a supplied end-of-action delimiter (EOA) closes the action, the model closes each dense state $s_k$ by predicting BOI, and an end-of-image delimiter (EOI) follows each chunk; without dense states, BOI follows the action.

\subsection{Unified Model Architecture}
\label{sec:architecture}

\looseness=-1
We build on a unified architecture in which a single network processes the interleaved context \citep{zhou2024transfusion} (Fig.~\ref{fig:architecture}, top): a text trunk $\phi$ and a visual expert $\theta$ with separate projections, normalizations, and feed-forward networks \citep{liang2024mixture,shi2025lmfusion}.  The two routes share attention at each of the $L$ transformer layers.  Each route projects its own normalized token features, $h_{\phi}$ for text and $h_{\theta}$ for video, and one attention runs over both,
\begin{equation}
    o=\operatorname{softmax}\!\Big(\frac{QK^{\top}}{\sqrt{d}}+M\Big)V,
    \qquad
    Q=\begin{bmatrix} h_{\phi}W^{Q}_{\phi}\\ h_{\theta}W^{Q}_{\theta}\end{bmatrix},
    \label{eq:shared_attention}
\end{equation}
with $o$ the attention output, $W^{Q}$ each route's query weights, $K$ and $V$ stacked the same way, and $d$ the key dimension.  Attention stays within one training window under the mask $M$, where text attends to preceding context, and visual tokens also attend within their own chunk.  The latent input, noise-level, and output layers belong to the visual expert $\theta$, which predicts the velocity $\widehat{v}_k$ of each chunk.  On the text side, the token embeddings enter the language model $\phi$, which our final model updates jointly with $\theta$ in a Transfusion-like architecture~\citep{zhou2024transfusion}.  For comparison across language integration levels, the frozen-LM setup, resembling LMFusion~\citep{shi2025lmfusion}, keeps $\phi$ fixed.  In the separate-encoder setup, resembling an MMDiT~\citep{esser2024scaling}, a frozen encoder $E$ reads the text alone, and its $n$-th-layer features $E^{(n)}$ enter a trainable text stream $\psi$ (including their input projection) that takes the place of $\phi$.  Our final model and the two comparison setups thus train
\begin{equation}
    \Theta_{\mathrm{joint}}=\{\phi,\theta\},\;\;
    \Theta_{\mathrm{frozen}}=\{\theta\},\;\;
    \Theta_{\mathrm{sep}}=\{\psi,\theta\}.
    \label{eq:setups}
\end{equation}

\subsection{Training Objectives}
\label{sec:objectives}

\looseness=-1
We train text and video in one sequence, noising chunks independently as in Diffusion Forcing \citep{chen2024diffusionforcing}.  For noise level $t_k\in[0,1]$ and Gaussian noise $\epsilon_k\sim\mathcal{N}(0,I)$, the noised chunk and target velocity are
\begin{equation}
    z_k=(1-t_k)x_k+t_k\epsilon_k,
    \qquad v_k^*=\epsilon_k-x_k.
    \label{eq:flow_path}
\end{equation}
The flow loss averages the squared error of $\widehat{v}_k$, predicted from $z_k$ and the preceding noised context, over the $D$ elements of each chunk and the $N$ chunks of a window,
\begin{equation}
    \mathcal{L}_{\mathrm{flow}}=\frac{1}{N}\sum_{k=0}^{N-1}\frac{1}{D}\big\|\widehat{v}_k-v_k^*\big\|_2^2.
    \label{eq:flow_loss}
\end{equation}
Adding next-token cross-entropy (CE) on text gives
\begin{equation}
    \mathcal{L}=\mathcal{L}_{\mathrm{flow}}+
    \lambda_{\mathrm{text}}\mathcal{L}_{\mathrm{CE}},
    \label{eq:joint_loss}
\end{equation}
\looseness=-1
where $\lambda_{\mathrm{text}}$ weights the CE term, averaged over all text targets: the scene state, actions, dense states, and the BOI and EOA delimiters.  Through the annotated dense states, the CE term trains the first factor of Eq.~\ref{eq:factorization}, and the flow loss trains the second.  Under matched dense-state supervision, the frozen LM and joint training share this objective, whose gradients pass through the text route into the visual expert.

\subsection{Rollout}
\label{sec:rollout_protocol}

\looseness=-1
During rollout, the initial context $(s_0,x_0)$ and the actions $a_k$ remain supplied inputs.  At each step $k\geq 1$, the model generates $s_k$ and then $x_k$ following Eq.~\ref{eq:factorization}.  The model decodes each dense state greedily until it predicts BOI or emits an end-of-sequence token, and the stop token stays out of the dense state.  Earlier predicted dense states stay in context, while earlier generated chunks are noised as in Eq.~\ref{eq:flow_path} at history noise $\tau\in[0,1]$ in place of the noise level $t_k$.

\section{Experiments}
\label{sec:experiments}

\subsection{Experimental Setup}
\label{sec:experiment_setup}

\begin{table}[t]
\centering
\caption{\looseness=-1 \textbf{Guidance-free rollout stability.}  Rollouts on 12.8s test windows of bot play (Solaris) and human play (VPT).  Valid is the share valid at the end, Horizon the mean valid duration, and Mess the share of out-of-range chunks over 6.4--12.6s.  Our final model, Joint training (+~$s_k$), is the most stable on every measure.}
\label{tab:rollout_stability}
\tablefont
\setlength{\tabcolsep}{2.3pt}
\begin{tabular}{@{}l ccc ccc@{}}
\toprule
& \multicolumn{3}{c}{Solaris ($n{=}135$)} & \multicolumn{3}{c}{VPT ($n{=}131$)} \\
\cmidrule(lr){2-4}\cmidrule(lr){5-7}
& Valid & Horizon & Mess & Valid & Horizon & Mess \\
Setup & (\%)\,$\uparrow$ & (s)\,$\uparrow$ & (\%)\,$\downarrow$ & (\%)\,$\uparrow$ & (s)\,$\uparrow$ & (\%)\,$\downarrow$ \\
\midrule
\multicolumn{7}{@{}l}{Clean history, $\tau=0$} \\
Separate encoder (+ $s_0$)        & 68 & 11.0 & 22.4 & 46 & 9.5 & 40.6 \\
Separate encoder (+ $s_k$)        & 79 & 11.6 & 15.8 & 50 & 9.3 & 41.3 \\
Frozen LM ($a_k$)     & 56 & 10.0 & 37.8 & 47 & 9.8 & 43.8 \\
Frozen LM (+ $s_0$)     & 56 & 10.4 & 32.4 & 33 & 8.4 & 54.7 \\
Frozen LM (+ $s_k$) & 54 & 10.5 & 34.7 & 32 & 8.2 & 55.5 \\
Joint training (+ $s_0$)  & 82 & 11.8 & 14.4 & 53 & 9.8 & 38.4 \\
\oursrow Joint training (+ $s_k$)     & \textbf{86} & \textbf{12.0} & \textbf{9.4} & \textbf{70} & \textbf{10.9} & \textbf{24.0} \\
\midrule
\multicolumn{7}{@{}l}{History noise $\tau=0.1$} \\
Separate encoder (+ $s_0$)        & 75 & 11.3 & 20.1 & 49 & 9.5 & 41.4 \\
Separate encoder (+ $s_k$)        & 78 & 11.4 & 16.7 & 48 & 9.5 & 40.0 \\
Frozen LM ($a_k$)     & 89 & 11.9 & 10.9 & 46 & 9.5 & 42.6 \\
Frozen LM (+ $s_0$)     & 78 & 11.3 & 18.8 & 35 & 8.4 & 53.0 \\
Frozen LM (+ $s_k$) & 82 & 11.7 & 14.9 & 43 & 9.2 & 47.3 \\
Joint training (+ $s_0$)  & 73 & 11.4 & 18.6 & 47 & 9.3 & 42.7 \\
\oursrow Joint training (+ $s_k$)     & \textbf{91} & \textbf{12.2} & \textbf{8.0} & \textbf{69} & \textbf{11.0} & \textbf{25.0} \\
\bottomrule
\end{tabular}
\end{table}

\paragraph{Models.}
We compare our final model with six models that each lower its language granularity, its language integration, or both, training all seven in the three setups of Fig.~\ref{fig:architecture}.  These setups span the integration levels of Fig.~\ref{fig:language_spectrum}, each found in current systems: a separate text or vision--language encoder, as in Wan2.1 \citep{wan2025wan}, HunyuanVideo \citep{kong2024hunyuanvideo}, LTX-2 \citep{hacohen2026ltx2}, \mbox{MiniMax} H3 \citep{minimax2026h3}, and Hy-Nomas \citep{chen2026hynomas}; shared attention with a frozen language model, as in LMFusion \citep{shi2025lmfusion} and Cosmos~3 \citep{nvidia2026cosmos3}; and joint training, as in Transfusion \citep{zhou2024transfusion}, BAGEL \citep{deng2025bagel}, and \mbox{SenseNova-U1} \citep{diao2026sensenova}.  Every model receives video history and the supplied actions $a_k$.  Models with dense states follow Eq.~\ref{eq:factorization}, and the others generate each chunk from $p(x_k \mid c_k)$, with no dense~states~in~$c_k$.
\begin{itemize}\addtolength{\itemsep}{-2.5pt}
    \item \looseness=-1 \textbf{\boldmath Separate encoder (+~$s_0$)}, resembling an MMDiT \citep{esser2024scaling}.  A frozen language model encodes the scene state $s_0$ and the actions $a_k$ for a trainable~text~stream.
    \item \looseness=-1 \textbf{\boldmath Separate encoder (+~$s_k$)} extends Separate encoder (+~$s_0$) with dense states $s_k$ from a separately trained VLM planner $q$, which reads the generated history and writes one dense state before each video chunk $x_k$, so that $p(s_k,x_k \mid c_k)=q(s_k \mid c_k)\,p(x_k \mid c_k,s_k)$.
    \item \looseness=-1 \textbf{\boldmath Frozen LM ($a_k$)}, resembling LMFusion \citep{shi2025lmfusion}.  A frozen language model reads the actions~$a_k$~alone.
    \item \looseness=-1 \textbf{\boldmath Frozen LM (+~$s_0$)} adds the scene state $s_0$ to its input.
    \item \looseness=-1 \textbf{\boldmath Frozen LM (+~$s_k$)} extends Frozen LM (+~$s_0$) to predict a dense state $s_k$ before each video chunk $x_k$.
    \item \looseness=-1 \textbf{\boldmath Joint training (+~$s_0$)}, a Transfusion-like architecture \citep{zhou2024transfusion}.  The language model trains with the visual expert.
    \item \looseness=-1 \textbf{\boldmath Joint training (+~$s_k$)}, our final model, extends Joint training (+~$s_0$) by writing its own dense state $s_k$ before each video chunk $x_k$.
\end{itemize}

\looseness=1
Frozen LM ($a_k$) reads no text that describes the scene, while the three (+~$s_0$) models read the scene state $s_0$ once per 12.8s test window, 0.08 text updates per second, near the 0.1 to 0.2 updates per second of video generators that read a prompt or plan once per clip of five to ten seconds \citep{wan2025wan,nvidia2026cosmos3,chen2026hynomas}.  In the three (+~$s_k$) models, a dense state precedes every 0.2s chunk, five text updates per second.  Matched in granularity, these three models differ in integration.  The three frozen-LM models separate the effects of the scene state and of predicted dense states, and the two joint-training models measure what dense states add once the language model trains.  Joint training (+~$s_k$) and Frozen LM (+~$s_k$) share the dense-state supervision, and only the former updates the language model.  Separate encoder (+~$s_0$) reads the same text as Frozen LM (+~$s_0$), and the two differ in whether the language model itself attends to the video and in whether the text route trains.  In Separate encoder (+~$s_k$), the VLM planner writes the dense states, as planners and prompt writers do for current video generators, and comparing this model with Joint training (+~$s_k$) measures what joint training adds over a separate~\mbox{planner}~and~\mbox{generator}.

\paragraph{Training.}
\looseness=-1
All models train on Minecraft bot play from Solaris \citep{michel2026solaris} and human play from VPT \citep{baker2022vpt}.  Visual flow matching alone trains both separate-encoder models, Frozen LM ($a_k$), and Frozen LM (+~$s_0$), whereas Frozen LM (+~$s_k$) and both joint-training models add CE with weight $\lambda_{\mathrm{text}}=0.2$ over all text targets.  Their text targets also include general text documents from TxT360 \citep{tang2024txt360,k2team2026k2horizon}, a corpus that combines filtered web pages with curated sources such as scientific papers, books, court opinions, patents, Wikipedia, and Stack Exchange.  We fine-tune the VLM planner with CE alone on the same annotated dense states, conditioning each one on the ground-truth history as in teacher forcing.  In every model, the language model (or text stream) and the visual expert derive from layerwise copies of Qwen3-VL-2B-Instruct \citep{bai2025qwen3vl,yang2025qwen3}, while the latent input and output layers are trained from scratch.  All models share the learning-rate schedule, training noise, and window length.

\begin{figure*}[t]
\centering
\includegraphics[width=\linewidth]{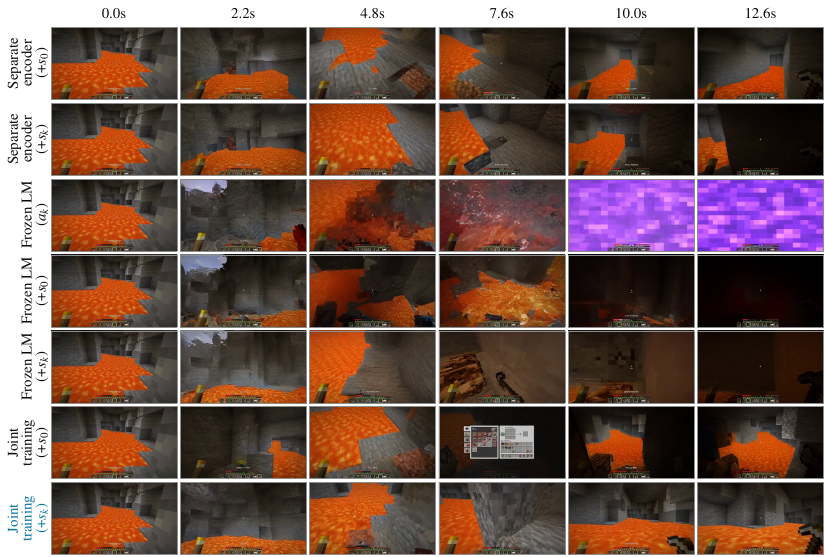}
\caption{\looseness=-1 \textbf{Rollout stability (drifting).}  The seven models on a human-play test episode in which the player sneaks along a lava lake in a stone cave, every row starting from the same frame.  Both our final model, Joint training (+~$s_k$), and Separate encoder (+~$s_0$) keep the lava lake and stone walls recognizable to the end, while Separate encoder (+~$s_k$) and the frozen-LM rows smear, recolor, or darken them.}
\label{fig:rollout_qualitative}
\end{figure*}

\subsection{Rollout Stability (Drifting)}
\label{sec:rollout_evaluation}

\paragraph{Setup.}
\looseness=-1
During rollout, errors accumulate in generated text and video, a common result of exposure bias: training uses ground-truth history, while inference uses the model's own outputs \citep{huang2025selfforcing}.  We evaluate from clean history, $\tau=0$, and at low history noise \citep{chen2024diffusionforcing,song2025historyguided}, $\tau=0.1$.  All conditions share the test windows and sampling seeds.  We sample every reported rollout without guidance.  To quantify error accumulation, we measure how long rollouts stay valid.  A rollout stays valid until most of its remaining chunks leave the range the ground-truth video itself spans in luminance, texture, palette, or frame-to-frame motion, and suppressed movement counts as out of range when the actions require visible change.

\begin{table}[t]
\centering
\caption{\looseness=-1 \textbf{Conventional video metrics.}  FVD and FID compare the rollouts of Tab.~\ref{tab:rollout_stability} at $\tau=0.1$ with the ground-truth video, and LPIPS compares each rollout with its ground truth over the first second and at look-away returns.  Our final model, Joint training (+~$s_k$), scores best on every measure.}
\label{tab:conventional_metrics}
\tablefont
\setlength{\tabcolsep}{2.6pt}
\begin{tabular}{@{}l cc cc cc@{}}
\toprule
& \multicolumn{2}{c}{FVD\,$\downarrow$} & \multicolumn{2}{c}{FID\,$\downarrow$} & \multicolumn{2}{c}{LPIPS\,$\downarrow$} \\
\cmidrule(lr){2-3}\cmidrule(lr){4-5}\cmidrule(lr){6-7}
Setup & Solaris & VPT & Solaris & VPT & 1s & Return \\
\midrule
Separate encoder (+ $s_0$)   & 72 & 172 & 25.6 & 33.7 & 0.197 & 0.460 \\
Separate encoder (+ $s_k$)   & 56 & 161 & 21.0 & 28.5 & 0.187 & 0.451 \\
Frozen LM ($a_k$)            & 61 & 297 & 20.3 & 51.4 & 0.188 & 0.456 \\
Frozen LM (+ $s_0$)          & 63 & 289 & 20.8 & 57.0 & 0.197 & 0.469 \\
Frozen LM (+ $s_k$)          & 52 & 171 & 18.3 & 31.9 & 0.192 & 0.456 \\
Joint training (+ $s_0$)     & 54 & 153 & 20.2 & 28.4 & 0.185 & 0.427 \\
\oursrow Joint training (+ $s_k$)     & \textbf{42} & \textbf{117} & \textbf{15.3} & \textbf{21.7} & \textbf{0.173} & \textbf{0.412} \\
\bottomrule
\end{tabular}
\end{table}

\begin{figure*}[t]
\centering
\includegraphics[width=\linewidth]{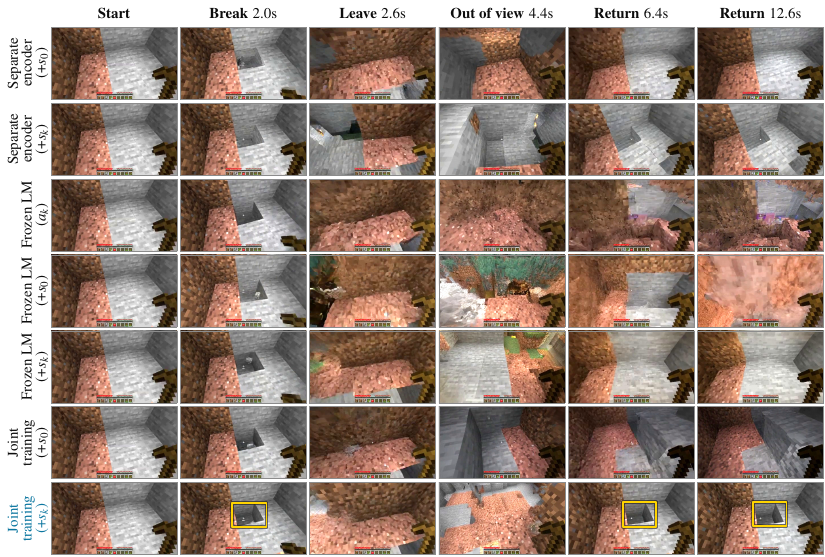}
\caption{\looseness=-1 \textbf{Block changes across a look-away.}  The player digs a stone block out of the floor of a small pit, then turns away and back; each row shows one model's rollout with the ground-truth action.  In both Return columns, the hole dug in Break should reappear at the same spot.  Our final model, Joint training (+~$s_k$), shows it there (boxed) and names it in its dense states after the change and on return.  Separate encoder (+~$s_k$) shows it too, while the other rows fill the hole or return to another place or a smeared view.}
\label{fig:block_qualitative}
\end{figure*}

\suppressfloats[t]
\begin{table}[t]
\centering
\caption{\looseness=-1 \textbf{Semantic revisit test.}  Success on 45 look-away events requires the same place and key objects on return (Same), a visible turn away (Away), and coherent views (Coherent).  Events count when the ground-truth video succeeds in both of two independent judge passes.  Short and Long split events at the 3.4s median absence.  Our final model, Joint training (+~$s_k$), succeeds more often than each separate-encoder and frozen-LM model at both.}
\label{tab:revisit_memory}
\tablefont
\setlength{\tabcolsep}{2.1pt}
\begin{tabular}{@{}l ccc ccc@{}}
\toprule
& \multicolumn{3}{c}{Revisit success (\%) $\uparrow$} & \multicolumn{3}{c}{Components (\%) $\uparrow$} \\
\cmidrule(lr){2-4}\cmidrule(lr){5-7}
Setup & \makebox[20.2pt]{All} & \makebox[20.2pt]{Short} & \makebox[20.2pt]{Long} & Same & Away & Coherent \\
\midrule
Separate encoder (+ $s_0$)        & 29 & 41 & 16 & 38 & 86 & 89 \\
Separate encoder (+ $s_k$)        & 32 & 37 & 27 & 43 & 82 & 91 \\
Frozen LM ($a_k$)     & 34 & 33 & 36 & 57 & 73 & 71 \\
Frozen LM (+ $s_0$)     & 36 & 30 & 41 & 46 & 86 & 69 \\
Frozen LM (+ $s_k$) & 31 & 37 & 25 & 44 & 82 & 86 \\
Joint training (+ $s_0$)  & 58 & 65 & 50 & 69 & 87 & \textbf{93} \\
\oursrow Joint training (+ $s_k$)     & \textbf{66} & \textbf{78} & \textbf{52} & \textbf{72} & \textbf{88} & \textbf{93} \\
\bottomrule
\end{tabular}
\end{table}

\begin{table}[t]
\centering
\caption{\looseness=-1 \textbf{Block changes across a look-away.}  On 41 test windows, the player breaks or places the crosshair block, turns away, and returns.  Made: the change appears only with the player's action.  Kept: it remains on return; Kept\,$|$\,made divides Kept by Made.  Same and Coherent score the rest of the scene.  Our final model, Joint training (+~$s_k$), keeps most changes it makes, while Separate encoder (+~$s_0$) and each frozen-LM model lose most of theirs.}
\label{tab:block_pairs}
\tablefont
\setlength{\tabcolsep}{2.5pt}
\begin{tabular}{@{}l ccc cc@{}}
\toprule
& \multicolumn{3}{c}{Block change (\%) $\uparrow$} & \multicolumn{2}{c}{Scene (\%) $\uparrow$} \\
\cmidrule(lr){2-4}\cmidrule(lr){5-6}
Setup & Made & Kept & Kept\,$|$\,made & Same & Coherent \\
\midrule
Separate encoder (+ $s_0$)        & 74 & 10 & 13 & 22 & 83 \\
Separate encoder (+ $s_k$)        & 74 & 37 & 49 & 50 & \textbf{93} \\
Frozen LM ($a_k$)     & 66 & 22 & 33 & 28 & 28 \\
Frozen LM (+ $s_0$)     & 71 & 20 & 28 & 21 & 29 \\
Frozen LM (+ $s_k$) & 57 & 15 & 26 & 26 & 63 \\
Joint training (+ $s_0$)  & 76 & 48 & 63 & 77 & 87 \\
\oursrow Joint training (+ $s_k$)     & \textbf{83} & \textbf{70} & \textbf{84} & \textbf{83} & 88 \\
\bottomrule
\end{tabular}
\end{table}

\paragraph{Results.}
\looseness=2
Our final model, Joint training (+~$s_k$), is more stable than each separate-encoder and frozen-LM model on every measure at both history-noise levels (Tab.~\ref{tab:rollout_stability}), and conventional video metrics agree (Tab.~\ref{tab:conventional_metrics}): it has the lowest FVD \citep{unterthiner2018fvd} and FID \citep{heusel2017fid} on both sources and the lowest LPIPS \citep{zhang2018lpips} against ground truth.  A blind vision--language judge, Claude Opus 5.5, also prefers it on both bot play and human play (appendix).  Frozen LM (+~$s_k$) receives the same supervision and predicts its own dense states, yet at $\tau=0.1$ it is only as stable as the frozen-LM models without dense states, and from clean history on human play it trails Frozen LM ($a_k$).  The gain therefore depends on training the language model, which narrows the information gap between the dense states and the video.  Joint training (+~$s_0$) falls short of Joint training (+~$s_k$) on every measure, showing that the gain needs the predicted dense states as well as the trainable language model.  Dense states with joint training also rescue rollouts from artifacts: about half of the Joint training (+~$s_k$) rollouts with an out-of-range chunk during 6.4--12.6s still end valid, a larger share than for any other model at both history-noise levels.  Each dense state restates the scene, giving the generator a fresh description to redraw from once a chunk smears or darkens.  Separate encoder (+~$s_0$) reads the same text as Frozen LM (+~$s_0$) through a text stream that trains with the generator, and it is more stable from clean history and on human play.  At $\tau=0.1$, Joint training (+~$s_k$) has its widest lead on \mbox{human} play, perhaps because the faster, more varied scenes there leave more for the dense state to describe.  On bot play from clean history, $\tau=0$, the frozen-LM models drift far more often than at $\tau=0.1$, and Joint training (+~$s_k$) keeps a longer valid horizon and under a third of their share of out-of-range chunks.  In the lava cave of Fig.~\ref{fig:rollout_qualitative}, under identical actions and seeds, Joint training (+~$s_k$) and Separate encoder (+~$s_0$) keep a coherent scene while Separate encoder (+~$s_k$) and the frozen-LM rows smear, recolor, or~darken~it.

\begin{figure}[t]
\centering
\scriptsize
\begin{minipage}[t]{0.485\linewidth}
\raggedright
{\scriptsize \textbf{Digging} 1.0s\quad action {\ttfamily attack}}\par\vspace{1pt}
``The right foreground shows \textbf{a gray stone floor with a black-and-white pixelated pattern}. \ldots{}''
\end{minipage}\hfill%
\begin{minipage}[t]{0.485\linewidth}
\raggedright
{\scriptsize \textbf{Break} 2.0s\quad action {\ttfamily idle}}\par\vspace{1pt}
``\ldots{} \textbf{A square hole in the stone floor, centered in the lower middle, reveals a darker void below}.''
\end{minipage}%
\par\vspace{2pt}
\includegraphics[width=\linewidth,trim=0 59.328bp 0 0,clip]{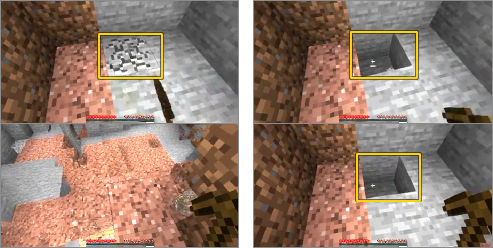}
\par\vspace{4pt}
\begin{minipage}[t]{0.485\linewidth}
\raggedright
{\scriptsize \textbf{Out of view} 4.4s\quad action {\ttfamily idle}}\par\vspace{1pt}
``The foreground shows reddish-brown dirt blocks with scattered gray gravel. \ldots{}''
\end{minipage}\hfill%
\begin{minipage}[t]{0.485\linewidth}
\raggedright
{\scriptsize \textbf{Return} 6.6s\quad action {\ttfamily idle}}\par\vspace{1pt}
``\ldots{} \textbf{A small, square opening at the center-right reveals a darker void beneath the stone floor}.''
\end{minipage}%
\par\vspace{2pt}
\includegraphics[width=\linewidth,trim=0 0 0 59.328bp,clip]{figures/state_sequence_img.pdf}
\caption{\looseness=-1 \textbf{What the model writes during a rollout.}  Dense states that our final model, Joint training (+~$s_k$), predicts in its rollout of Fig.~\ref{fig:block_qualitative}, each written before the generated chunk below it, naming the square hole after it is dug out and again on return.}
\label{fig:state_sequence}
\end{figure}

\subsection{Memory}
\label{sec:memory_evaluation}

\paragraph{Semantic Revisit Test.}
\looseness=-1
A world model remembers a scene when the scene reappears after the camera turns away and returns.  On the test windows of Sec.~\ref{sec:rollout_evaluation}, we detect look-aways from the supplied camera actions alone and score every model on the same events, with past frames and earlier dense states still in context.  The blind judge sees each video's view before departure, while away, and at the return, and decides whether the return shows the same place and key objects, whether the camera visibly turned away, and whether the departure and return views are coherent; revisit success requires all three on events where the ground-truth video succeeds.

\paragraph{Block-Change Test.}
\looseness=0
Memory also covers a scene the player has changed, which we call dynamic memory.  We test this on 41 further human-play test windows whose ground-truth video shows the change, each opening just before the player breaks or places the block at the crosshair.  Every model runs each window twice from the same seed, once with the ground-truth action and once with idle actions in its place, and both rollouts then turn 180$^\circ$ away, hold for two seconds, and turn back.  The blind judge sees one rollout at a time, without its actions, and reports whether the block at the crosshair is removed, added, or unchanged after the action and on return.  A change counts as made when the rollout with the action shows it and its idle twin shows none, and as kept when the same holds on return.  The idle twin thereby separates action-caused changes from spontaneous ones.  Frames from before and after the change are both in context, and a model keeps the change only if it follows the~\mbox{later}~ones.

\paragraph{Results.}
\looseness=-1
Joint training (+~$s_k$), our final model, returns to the established scene more often than each separate-encoder and frozen-LM model after both short and long absences (Tab.~\ref{tab:revisit_memory}).  Incoherent views make up nearly half of the failed returns for Frozen LM ($a_k$) and Frozen LM (+~$s_0$).  Both separate-encoder models and Frozen LM (+~$s_k$) keep most of their returns coherent, yet about half of their coherent returns show a different place, while Joint training (+~$s_k$) usually returns to the same place.  The trainable language model and the dense states both contribute: Joint training (+~$s_0$), which predicts no dense states, already succeeds far more often than the separate-encoder and frozen-LM models, and dense states raise success further.  In the block-change test, Joint training (+~$s_k$) also keeps most of the changes it makes, while Separate encoder (+~$s_0$) and each frozen-LM model lose most of their own (Tab.~\ref{tab:block_pairs}).  Dense states improve this dynamic memory: Joint training (+~$s_k$) keeps the change in many more windows than Joint training (+~$s_0$).  In Fig.~\ref{fig:block_qualitative}, Joint training (+~$s_k$) keeps a hole dug in a stone floor through the look-away, and its predicted dense states name the hole after the change and again on return (Fig.~\ref{fig:state_sequence}), giving the generator the latest state of the scene in text.  Frozen LM (+~$s_k$) predicts dense states too, yet among coherent returns to the same place it keeps far fewer of its changes than Joint training (+~$s_k$), consistent with a wider information gap when the language model stays frozen.  Separate encoder (+~$s_0$) keeps the fewest changes, and most of its coherent returns show another place.  With a VLM planner writing its dense states, Separate encoder (+~$s_k$) keeps about half of the changes it makes, fewer than Joint training (+~$s_k$), which writes its own dense states.  Frozen LM ($a_k$) and Frozen LM (+~$s_0$) often render the change, and when they lose it, the view on return is usually incoherent.  Once the language model trains, dense states thus add more to remembering what changed in a scene than to returning to one that~stayed~the~same.

\section{Discussion and Conclusions}
\label{sec:discussion}

\looseness=-1
We pushed language centricity along both granularity and integration: before every video chunk, a language model writes a dense state of the scene, and a jointly trained video generator renders the chunk.  Combining dense states with joint training closes more of the information gap than keeping the language model frozen or omitting dense states: rollouts drift less, recover from artifacts and return to revisited scenes more often, and keep block changes across a look-away.  Language offers a compact way to describe the world, refined by people over a long history, and our results show that relying on it at every step, through a jointly trained language model, improves both stability and memory.

\paragraph{Limitations and Future Work.}
\looseness=-1
Our work remains limited to Minecraft, so further experiments should measure transfer across environments and the effects of model size, data volume, and training compute.  We also rely on current video-understanding backbones, which are weak at temporal and spatial reasoning \citep{cheng2025vstar,xu2026temporal}, and stronger ones could improve history reading and annotated dense states.  For longer rollouts, linear and sparse attention \citep{child2019generating,katharopoulos2020transformers} could reduce the cost of interleaved text--video histories.

\section*{AI Use Statement}
\looseness=-1
In this work, we used generative AI tools (LLM-based assistants) to edit the paper for grammar and readability and to accelerate the implementation of our experiments and the supplementary code.  All AI-assisted work was reviewed and verified by the authors, and we take responsibility for the final content of this paper.

\section*{Impact Statement}
\looseness=-1
Our models generate only Minecraft gameplay, which limits direct misuse, but the same recipe applied to real-world video could produce misleading footage, and releasing such models would call for safeguards such as provenance marks.  The VPT human play consists of Minecraft videos with keyboard and mouse actions that OpenAI collected from paid contractors and released publicly \citep{baker2022vpt}, and Solaris consists entirely of bot play \citep{michel2026solaris}; since we collected no new data from people, no ethics board review was carried out.  We will release our code.

\makeatletter
\let\rbBibitem\bibitem
\renewcommand{\bibitem}[2][]{\ifnum\pdfstrcmp{#2}{zhang2018lpips}=0 \enlargethispage{-219pt}\fi\rbBibitem[#1]{#2}}
\makeatother
\bibliography{references}

\begin{thebibliography}{169}
\providecommand{\natexlab}[1]{#1}
\providecommand{\url}[1]{\texttt{#1}}
\expandafter\ifx\csname urlstyle\endcsname\relax
  \providecommand{\doi}[1]{doi: #1}\else
  \providecommand{\doi}{doi: \begingroup \urlstyle{rm}\Url}\fi

\bibitem[Ajay et~al.(2023)Ajay, Han, Du, Li, Gupta, Jaakkola, Tenenbaum,
  Kaelbling, Srivastava, and Agrawal]{ajay2023compositional}
Ajay, A., Han, S., Du, Y., Li, S., Gupta, A., Jaakkola, T., Tenenbaum, J.,
  Kaelbling, L., Srivastava, A., and Agrawal, P.
\newblock Compositional foundation models for hierarchical planning.
\newblock In \emph{NeurIPS}, 2023.

\bibitem[Bai et~al.(2025)Bai, Cai, Chen, Chen, Chen, Cheng, Deng, Ding, Gao,
  Ge, Ge, Guo, Huang, Huang, Huang, Hui, Jiang, Li, Li, Li, Li, Lin, Lin, Liu,
  Liu, Liu, Liu, Liu, Liu, Lu, Luo, Lv, Men, Meng, Ren, Ren, Song, Sun, Tang,
  Tu, Wan, Wang, Wang, Wang, Wang, Xie, Xu, Xu, Xu, Yang, Yang, Yang, Yang, Yu,
  Zhang, Zhang, Zhang, Zheng, Zhong, Zhou, Zhou, Zhou, Zhu, and
  Zhu]{bai2025qwen3vl}
Bai, S., Cai, Y., Chen, R., Chen, K., Chen, X., Cheng, Z., Deng, L., Ding, W.,
  Gao, C., Ge, C., Ge, W., Guo, Z., Huang, Q., Huang, J., Huang, F., Hui, B.,
  Jiang, S., Li, Z., Li, M., Li, M., Li, K., Lin, Z., Lin, J., Liu, X., Liu,
  J., Liu, C., Liu, Y., Liu, D., Liu, S., Lu, D., Luo, R., Lv, C., Men, R.,
  Meng, L., Ren, X., Ren, X., Song, S., Sun, Y., Tang, J., Tu, J., Wan, J.,
  Wang, P., Wang, P., Wang, Q., Wang, Y., Xie, T., Xu, Y., Xu, H., Xu, J.,
  Yang, Z., Yang, M., Yang, J., Yang, A., Yu, B., Zhang, F., Zhang, H., Zhang,
  X., Zheng, B., Zhong, H., Zhou, J., Zhou, F., Zhou, J., Zhu, Y., and Zhu, K.
\newblock {Qwen3-VL} technical report.
\newblock In \emph{arXiv:2511.21631}, 2025.

\bibitem[Baker et~al.(2022)Baker, Akkaya, Zhokhov, Huizinga, Tang, Ecoffet,
  Houghton, Sampedro, and Clune]{baker2022vpt}
Baker, B., Akkaya, I., Zhokhov, P., Huizinga, J., Tang, J., Ecoffet, A.,
  Houghton, B., Sampedro, R., and Clune, J.
\newblock Video {PreTraining} ({VPT}): Learning to act by watching unlabeled
  online videos.
\newblock In \emph{NeurIPS}, 2022.

\bibitem[Balaji et~al.(2022)Balaji, Nah, Huang, Vahdat, Song, Zhang, Kreis,
  Aittala, Aila, Laine, Catanzaro, Karras, and Liu]{balaji2022ediffi}
Balaji, Y., Nah, S., Huang, X., Vahdat, A., Song, J., Zhang, Q., Kreis, K.,
  Aittala, M., Aila, T., Laine, S., Catanzaro, B., Karras, T., and Liu, M.-Y.
\newblock {eDiff-I}: Text-to-image diffusion models with an ensemble of expert
  denoisers.
\newblock In \emph{arXiv:2211.01324}, 2022.

\bibitem[Betker et~al.(2023)Betker, Goh, Jing, Brooks, Wang, Li, Ouyang,
  Zhuang, Lee, Guo, Manassra, Dhariwal, Chu, Jiao, and
  Ramesh]{betker2023bettercaptions}
Betker, J., Goh, G., Jing, L., Brooks, T., Wang, J., Li, L., Ouyang, L.,
  Zhuang, J., Lee, J., Guo, Y., Manassra, W., Dhariwal, P., Chu, C., Jiao, Y.,
  and Ramesh, A.
\newblock Improving image generation with better captions.
\newblock In \emph{OpenAI}, 2023.

\bibitem[Black et~al.(2024)Black, Nakamoto, Atreya, Walke, Finn, Kumar, and
  Levine]{black2023susie}
Black, K., Nakamoto, M., Atreya, P., Walke, H., Finn, C., Kumar, A., and
  Levine, S.
\newblock Zero-shot robotic manipulation with pretrained image-editing
  diffusion models.
\newblock In \emph{ICLR}, 2024.

\bibitem[Black et~al.(2025{\natexlab{a}})Black, Brown, Darpinian, Dhabalia,
  Driess, Esmail, Equi, Finn, Fusai, Galliker, Ghosh, Groom, Hausman, Ichter,
  Jakubczak, Jones, Ke, LeBlanc, Levine, Li-Bell, Mothukuri, Nair, Pertsch,
  Ren, Shi, Smith, Springenberg, Stachowicz, Tanner, Vuong, Walke, Walling,
  Wang, Yu, and Zhilinsky]{physicalintelligence2025pi05}
Black, K., Brown, N., Darpinian, J., Dhabalia, K., Driess, D., Esmail, A.,
  Equi, M., Finn, C., Fusai, N., Galliker, M.~Y., Ghosh, D., Groom, L.,
  Hausman, K., Ichter, B., Jakubczak, S., Jones, T., Ke, L., LeBlanc, D.,
  Levine, S., Li-Bell, A., Mothukuri, M., Nair, S., Pertsch, K., Ren, A.~Z.,
  Shi, L.~X., Smith, L., Springenberg, J.~T., Stachowicz, K., Tanner, J.,
  Vuong, Q., Walke, H., Walling, A., Wang, H., Yu, L., and Zhilinsky, U.
\newblock $\pi_{0.5}$: A vision-language-action model with open-world
  generalization.
\newblock In \emph{CoRL}, 2025{\natexlab{a}}.

\bibitem[Black et~al.(2025{\natexlab{b}})Black, Brown, Driess, Esmail, Equi,
  Finn, Fusai, Groom, Hausman, Ichter, Jakubczak, Jones, Ke, Levine, Li-Bell,
  Mothukuri, Nair, Pertsch, Shi, Tanner, Vuong, Walling, Wang, and
  Zhilinsky]{black2024pi0}
Black, K., Brown, N., Driess, D., Esmail, A., Equi, M., Finn, C., Fusai, N.,
  Groom, L., Hausman, K., Ichter, B., Jakubczak, S., Jones, T., Ke, L., Levine,
  S., Li-Bell, A., Mothukuri, M., Nair, S., Pertsch, K., Shi, L.~X., Tanner,
  J., Vuong, Q., Walling, A., Wang, H., and Zhilinsky, U.
\newblock $\pi_0$: A vision-language-action flow model for general robot
  control.
\newblock In \emph{RSS}, 2025{\natexlab{b}}.

\bibitem[Brooks et~al.(2023)Brooks, Holynski, and
  Efros]{brooks2023instructpix2pix}
Brooks, T., Holynski, A., and Efros, A.~A.
\newblock {InstructPix2Pix}: Learning to follow image editing instructions.
\newblock In \emph{CVPR}, 2023.

\bibitem[Brooks et~al.(2024)Brooks, Peebles, Holmes, DePue, Guo, Jing, Schnurr,
  Taylor, Luhman, Luhman, Ng, Wang, and Ramesh]{brooks2024sora}
Brooks, T., Peebles, B., Holmes, C., DePue, W., Guo, Y., Jing, L., Schnurr, D.,
  Taylor, J., Luhman, T., Luhman, E., Ng, C., Wang, R., and Ramesh, A.
\newblock Video generation models as world simulators.
\newblock In \emph{OpenAI}, 2024.

\bibitem[Bruce et~al.(2024)Bruce, Dennis, Edwards, Parker-Holder, Shi, Hughes,
  Lai, Mavalankar, Steigerwald, Apps, Aytar, Bechtle, Behbahani, Chan, Heess,
  Gonzalez, Osindero, Ozair, Reed, Zhang, Zolna, Clune, De~Freitas, Singh, and
  Rockt\"{a}schel]{bruce2024genie}
Bruce, J., Dennis, M.~D., Edwards, A., Parker-Holder, J., Shi, Y., Hughes, E.,
  Lai, M., Mavalankar, A., Steigerwald, R., Apps, C., Aytar, Y., Bechtle, S.
  M.~E., Behbahani, F., Chan, S. C.~Y., Heess, N., Gonzalez, L., Osindero, S.,
  Ozair, S., Reed, S., Zhang, J., Zolna, K., Clune, J., De~Freitas, N., Singh,
  S., and Rockt\"{a}schel, T.
\newblock {Genie}: Generative interactive environments.
\newblock In \emph{ICML}, 2024.

\bibitem[Cai et~al.(2026)Cai, Yang, Zhang, Guo, Xiao, Yang, Xu, Yang, Yuille,
  Guibas, Agrawala, Jiang, and Wetzstein]{cai2026moc}
Cai, S., Yang, C., Zhang, L., Guo, Y., Xiao, J., Yang, Z., Xu, Y., Yang, Z.,
  Yuille, A., Guibas, L., Agrawala, M., Jiang, L., and Wetzstein, G.
\newblock Mixture of contexts for long video generation.
\newblock In \emph{ICLR}, 2026.

\bibitem[{Chameleon Team}(2024)]{team2024chameleon}
{Chameleon Team}.
\newblock Chameleon: Mixed-modal early-fusion foundation models.
\newblock In \emph{arXiv:2405.09818}, 2024.

\bibitem[Chan et~al.(2026)Chan, Zhang, Zheng, Wang, Zhu, Chen, Zhou, and
  Lu]{chan2026stateworldmodels}
Chan, Y.~K., Zhang, Y., Zheng, W., Wang, X., Zhu, Z., Chen, L., Zhou, J., and
  Lu, J.
\newblock State world models: Execute the rules, generate the pixels.
\newblock In \emph{arXiv:2610.26811}, 2026.

\bibitem[Cheang et~al.(2024)Cheang, Chen, Jing, Kong, Li, Li, Liu, Wu, Xu,
  Yang, Zhang, and Zhu]{cheang2024gr2}
Cheang, C.-L., Chen, G., Jing, Y., Kong, T., Li, H., Li, Y., Liu, Y., Wu, H.,
  Xu, J., Yang, Y., Zhang, H., and Zhu, M.
\newblock {GR-2}: A generative video-language-action model with web-scale
  knowledge for robot manipulation.
\newblock In \emph{arXiv:2410.06158}, 2024.

\bibitem[Chen et~al.(2024{\natexlab{a}})Chen, Mart{\'i}~Mons{\'o}, Du,
  Simchowitz, Tedrake, and Sitzmann]{chen2024diffusionforcing}
Chen, B., Mart{\'i}~Mons{\'o}, D., Du, Y., Simchowitz, M., Tedrake, R., and
  Sitzmann, V.
\newblock {Diffusion Forcing}: Next-token prediction meets full-sequence
  diffusion.
\newblock In \emph{NeurIPS}, 2024{\natexlab{a}}.

\bibitem[Chen et~al.(2025{\natexlab{a}})Chen, Moutakanni, Chung, Bang, Ji,
  Bolourchi, and Fung]{vlwm2025}
Chen, D., Moutakanni, T., Chung, W., Bang, Y., Ji, Z., Bolourchi, A., and Fung,
  P.
\newblock Planning with reasoning using vision language world model.
\newblock In \emph{arXiv:2509.02722}, 2025{\natexlab{a}}.

\bibitem[Chen et~al.(2024{\natexlab{b}})Chen, Yu, Ge, Yao, Xie, Wu, Wang, Kwok,
  Luo, Lu, and Li]{chen2023pixartalpha}
Chen, J., Yu, J., Ge, C., Yao, L., Xie, E., Wu, Y., Wang, Z., Kwok, J., Luo,
  P., Lu, H., and Li, Z.
\newblock {PixArt-$\alpha$}: Fast training of diffusion transformer for
  photorealistic text-to-image synthesis.
\newblock In \emph{ICLR}, 2024{\natexlab{b}}.

\bibitem[Chen et~al.(2025{\natexlab{b}})Chen, Xu, Pan, Hu, Qin, Goldstein,
  Huang, Zhou, Xie, Savarese, Xue, Xiong, and Xu]{chen2025blip3o}
Chen, J., Xu, Z., Pan, X., Hu, Y., Qin, C., Goldstein, T., Huang, L., Zhou, T.,
  Xie, S., Savarese, S., Xue, L., Xiong, C., and Xu, R.
\newblock {BLIP3-o}: A family of fully open unified multimodal
  models---architecture, training and dataset.
\newblock In \emph{arXiv:2505.09568}, 2025{\natexlab{b}}.

\bibitem[Chen et~al.(2026{\natexlab{a}})Chen, Cheng, Deng, Hang, Hou, Li, Liu,
  Lu, Tang, Tang, Teng, Tian, Wang, Wang, Wang, Wu, Yang, Yu, Zhao, Cao, Chen,
  Duan, Han, Han, Jiang, Li, Liang, Ma, Wang, Wang, Wu, Xing, Ying, Yu, Zhang,
  Zhou, Zhou, and Zou]{chen2026hynomas}
Chen, Q., Cheng, J., Deng, X., Hang, T., Hou, J., Li, J., Liu, Y., Lu, T.,
  Tang, J., Tang, Y., Teng, Y., Tian, Y., Wang, H., Wang, W., Wang, X., Wu, X.,
  Yang, M., Yu, Y., Zhao, R., Cao, L., Chen, L., Duan, H., Han, J., Han, M.,
  Jiang, E., Li, S., Liang, Y., Ma, Q., Wang, C., Wang, L., Wu, B., Xing, K.,
  Ying, R., Yu, Z., Zhang, K., Zhou, Y., Zhou, Z., and Zou, K.
\newblock {Hy-Nomas}: Towards free-form interactive world generation.
\newblock In \emph{arXiv:2610.36729}, 2026{\natexlab{a}}.

\bibitem[Chen et~al.(2026{\natexlab{b}})Chen, Wang, Li, Qin, Shi, Li, Hu,
  Zhang, Wang, Chen, Wang, Wang, Yang, Xu, Wu, Mu, Yang, Dong, and
  Luo]{chen2026rmbench}
Chen, T., Wang, Y., Li, M., Qin, Y., Shi, H., Li, Z., Hu, Y., Zhang, Y., Wang,
  K., Chen, Y., Wang, H., Wang, J., Yang, T., Xu, R., Wu, R., Mu, Y., Yang, Y.,
  Dong, H., and Luo, P.
\newblock {RMBench}: Memory-dependent robotic manipulation benchmark with
  insights into policy design.
\newblock In \emph{arXiv:2603.01229}, 2026{\natexlab{b}}.

\bibitem[Chen et~al.(2025{\natexlab{c}})Chen, Wu, Liu, Pan, Liu, Xie, Yu, and
  Ruan]{chen2025januspro}
Chen, X., Wu, Z., Liu, X., Pan, Z., Liu, W., Xie, Z., Yu, X., and Ruan, C.
\newblock {Janus-Pro}: Unified multimodal understanding and generation with
  data and model scaling.
\newblock In \emph{arXiv:2501.17811}, 2025{\natexlab{c}}.

\bibitem[Chen et~al.(2026{\natexlab{c}})Chen, Lin, and
  Zhang]{chen2026codeworldmodel}
Chen, Y., Lin, G., and Zhang, C.
\newblock Code world model: Coding agent as world brain.
\newblock In \emph{arXiv:2608.25927}, 2026{\natexlab{c}}.

\bibitem[Chen et~al.(2026{\natexlab{d}})Chen, Deng, Li, Yuan, and
  Fan]{chen2026contextscaling}
Chen, Z., Deng, C., Li, K., Yuan, H., and Fan, H.
\newblock Scaling properties of text conditioning in visual generation.
\newblock In \emph{arXiv:2607.29679}, 2026{\natexlab{d}}.

\bibitem[Cheng et~al.(2026{\natexlab{a}})Cheng, Hou, Tao, and
  Liao]{cheng2026videoasanswer}
Cheng, J., Hou, L., Tao, X., and Liao, J.
\newblock {Video-as-Answer}: Predict and generate next video event with
  {Joint-GRPO}.
\newblock In \emph{CVPR}, 2026{\natexlab{a}}.

\bibitem[Cheng et~al.(2026{\natexlab{b}})Cheng, Hu, Liu, Si, Li, and
  Gong]{cheng2025vstar}
Cheng, Z., Hu, J., Liu, Z., Si, C., Li, W., and Gong, S.
\newblock {V-STaR}: Benchmarking {Video-LLMs} on video spatio-temporal
  reasoning.
\newblock In \emph{CVPR Findings}, 2026{\natexlab{b}}.

\bibitem[Child et~al.(2019)Child, Gray, Radford, and
  Sutskever]{child2019generating}
Child, R., Gray, S., Radford, A., and Sutskever, I.
\newblock Generating long sequences with sparse transformers.
\newblock In \emph{arXiv:1904.10509}, 2019.

\bibitem[Cui et~al.(2026)Cui, Wu, Li, Yang, Li, Wang, Bai, Ban, and
  Hsieh]{cui2026selfforcingpp}
Cui, J., Wu, J., Li, M., Yang, T., Li, X., Wang, R., Bai, A., Ban, Y., and
  Hsieh, C.-J.
\newblock {Self-Forcing++}: Towards minute-scale high-quality video generation.
\newblock In \emph{ICLR}, 2026.

\bibitem[Cui et~al.(2025)Cui, Chen, Deng, Huang, Li, Liu, Liu, Luo, Wang, Wang,
  Wang, Wang, Zhang, Zhao, Pan, Li, Hao, Ma, Chen, Ao, Huang, Wang, and
  Wang]{cui2025emu35}
Cui, Y., Chen, H., Deng, H., Huang, X., Li, X., Liu, J., Liu, Y., Luo, Z.,
  Wang, J., Wang, W., Wang, Y., Wang, C., Zhang, F., Zhao, Y., Pan, T., Li, X.,
  Hao, Z., Ma, W., Chen, Z., Ao, Y., Huang, T., Wang, Z., and Wang, X.
\newblock {Emu3.5}: Native multimodal models are world learners.
\newblock In \emph{arXiv:2510.26583}, 2025.

\bibitem[Dainese et~al.(2024)Dainese, Merler, Alakuijala, and
  Marttinen]{dainese2024gifmcts}
Dainese, N., Merler, M., Alakuijala, M., and Marttinen, P.
\newblock Generating code world models with large language models guided by
  {Monte Carlo} tree search.
\newblock In \emph{NeurIPS}, 2024.

\bibitem[{Decart} et~al.(2024){Decart}, Quevedo, McIntyre, Campbell, Chen, and
  Wachen]{decart2024oasis}
{Decart}, Quevedo, J., McIntyre, Q., Campbell, S., Chen, X., and Wachen, R.
\newblock {Oasis}: A universe in a transformer.
\newblock In \emph{Decart}, 2024.

\bibitem[Deng et~al.(2025)Deng, Zhu, Li, Gou, Li, Wang, Zhong, Yu, Nie, Song,
  Shi, and Fan]{deng2025bagel}
Deng, C., Zhu, D., Li, K., Gou, C., Li, F., Wang, Z., Zhong, S., Yu, W., Nie,
  X., Song, Z., Shi, G., and Fan, H.
\newblock Emerging properties in unified multimodal pretraining.
\newblock In \emph{arXiv:2505.14683}, 2025.

\bibitem[Diao et~al.(2026)Diao, Wu, Deng, Wang, Bai, Wu, Fan, Ye, Tong, Fan,
  Li, Wang, Cao, Lin, Yang, Cai, Niu, Zhu, Liu, Lv, Yu, Xie, Wang, Fan, Li, Lu,
  Ni, Xu, Liang, Shi, Dai, Wang, Qian, Gao, Liu, Sun, Shen, Wang, Ma, Yang,
  Xie, Li, Zhong, Kong, Shi, Gao, Yao, Wang, Bai, Lin, Yin, Sun, Gong, Wang,
  Lu, Yang, Liu, and Lin]{diao2026sensenova}
Diao, H., Wu, P., Deng, H., Wang, J., Bai, S., Wu, S., Fan, W., Ye, W., Tong,
  W., Fan, X., Li, Y., Wang, Y., Cao, Z., Lin, Z., Yang, Z., Cai, Z., Niu, Y.,
  Zhu, Y., Liu, B., Lv, C., Yu, H., Xie, H., Wang, H., Fan, J., Li, J., Lu, J.,
  Ni, J., Xu, J., Liang, K., Shi, L., Dai, L., Wang, L., Qian, O., Gao, P.,
  Liu, P., Sun, Q., Shen, R., Wang, R., Ma, S., Yang, S., Xie, S., Li, S.,
  Zhong, T., Kong, X., Shi, X., Gao, Y., Yao, Y., Wang, Y., Bai, Z., Lin, Z.,
  Yin, Z., Sun, W., Gong, R., Wang, Q., Lu, L., Yang, L., Liu, Z., and Lin, D.
\newblock {SenseNova-U1}: Unifying multimodal understanding and generation with
  {NEO-unify} architecture.
\newblock In \emph{arXiv:2605.12500}, 2026.

\bibitem[Driess et~al.(2025)Driess, Springenberg, Ichter, Yu, Li-Bell, Pertsch,
  Ren, Walke, Vuong, Shi, and Levine]{driess2025knowledge}
Driess, D., Springenberg, J.~T., Ichter, B., Yu, L., Li-Bell, A., Pertsch, K.,
  Ren, A.~Z., Walke, H., Vuong, Q., Shi, L.~X., and Levine, S.
\newblock Knowledge insulating vision-language-action models: Train fast, run
  fast, generalize better.
\newblock In \emph{NeurIPS}, 2025.

\bibitem[Du et~al.(2023)Du, Yang, Dai, Dai, Nachum, Tenenbaum, Schuurmans, and
  Abbeel]{du2023unipi}
Du, Y., Yang, M., Dai, B., Dai, H., Nachum, O., Tenenbaum, J.~B., Schuurmans,
  D., and Abbeel, P.
\newblock Learning universal policies via text-guided video generation.
\newblock In \emph{NeurIPS}, 2023.

\bibitem[Du et~al.(2024)Du, Yang, Florence, Xia, Wahid, Ichter, Sermanet, Yu,
  Abbeel, Tenenbaum, Kaelbling, Zeng, and Tompson]{du2024vlp}
Du, Y., Yang, M., Florence, P., Xia, F., Wahid, A., Ichter, B., Sermanet, P.,
  Yu, T., Abbeel, P., Tenenbaum, J.~B., Kaelbling, L., Zeng, A., and Tompson,
  J.
\newblock Video language planning.
\newblock In \emph{ICLR}, 2024.

\bibitem[Esser et~al.(2024)Esser, Kulal, Blattmann, Entezari, M{\"u}ller,
  Saini, Levi, Lorenz, Sauer, Boesel, Podell, Dockhorn, English, and
  Rombach]{esser2024scaling}
Esser, P., Kulal, S., Blattmann, A., Entezari, R., M{\"u}ller, J., Saini, H.,
  Levi, Y., Lorenz, D., Sauer, A., Boesel, F., Podell, D., Dockhorn, T.,
  English, Z., and Rombach, R.
\newblock Scaling rectified flow transformers for high-resolution image
  synthesis.
\newblock In \emph{ICML}, 2024.

\bibitem[{FAIR CodeGen Team} et~al.(2025){FAIR CodeGen Team}, Copet,
  Carbonneaux, Cohen, Gehring, Kahn, Kossen, Kreuk, McMilin, Meyer, Wei, Zhang,
  Zheng, Armengol-Estap{\'e}, Bashiri, Beck, Chambon, Charnalia, Cummins,
  Decugis, Fisches, Fleuret, Gloeckle, Gu, Hassid, Haziza, Youbi~Idrissi,
  Keller, Kindi, Leather, Maimon, Markosyan, Massa, Mazar{\'e}, Mella, Murray,
  Muzumdar, O'Hearn, Pagliardini, Pedchenko, Remez, Seeker, Selvi, Sultan,
  Wang, Wehrstedt, Yoran, Zhang, Cohen, Adi, and Synnaeve]{faircodegen2025cwm}
{FAIR CodeGen Team}, Copet, J., Carbonneaux, Q., Cohen, G., Gehring, J., Kahn,
  J., Kossen, J., Kreuk, F., McMilin, E., Meyer, M., Wei, Y., Zhang, D., Zheng,
  K., Armengol-Estap{\'e}, J., Bashiri, P., Beck, M., Chambon, P., Charnalia,
  A., Cummins, C., Decugis, J., Fisches, Z.~V., Fleuret, F., Gloeckle, F., Gu,
  A., Hassid, M., Haziza, D., Youbi~Idrissi, B., Keller, C., Kindi, R.,
  Leather, H., Maimon, G., Markosyan, A., Massa, F., Mazar{\'e}, P.-E., Mella,
  V., Murray, N., Muzumdar, K., O'Hearn, P., Pagliardini, M., Pedchenko, D.,
  Remez, T., Seeker, V., Selvi, M., Sultan, O., Wang, S., Wehrstedt, L., Yoran,
  O., Zhang, L., Cohen, T., Adi, Y., and Synnaeve, G.
\newblock {CWM}: An open-weights {LLM} for research on code generation with
  world models.
\newblock In \emph{arXiv:2510.02387}, 2025.

\bibitem[Fan et~al.(2026)Fan, Diao, Wu, and Liu]{fan2026spectralforcing}
Fan, W., Diao, H., Wu, P., and Liu, Z.
\newblock Show the signal, hide the noise: {Spectral Forcing} for pixel-space
  diffusion.
\newblock In \emph{arXiv:2606.15236}, 2026.

\bibitem[Fang et~al.(2026)Fang, Lu, Qian, Wang, and Shou]{fang2026donk}
Fang, G., Lu, D., Qian, S., Wang, X., and Shou, M.~Z.
\newblock {DONK}: Multiplayer world models with generative world state.
\newblock In \emph{arXiv:2612.17162}, 2026.

\bibitem[Fang et~al.(2027{\natexlab{a}})Fang, Mei, Jiang, Sun, Zheng, Tan,
  Sunkavalli, Pavlakos, Huang, and Hu]{fang2027agiworld}
Fang, S., Mei, Y., Jiang, H., Sun, X., Zheng, H., Tan, H., Sunkavalli, K.,
  Pavlakos, G., Huang, Q., and Hu, Y.
\newblock {AgiWorld}: An agentic video world model for building persistent
  worlds.
\newblock In \emph{ICLR}, 2027{\natexlab{a}}.

\bibitem[Fang et~al.(2027{\natexlab{b}})Fang, Shao, Zhu, Xiao, Chen, Liu, Fu,
  Cao, Zhai, and Zha]{fang2026coder}
Fang, Z., Shao, Y., Zhu, K., Xiao, J., Chen, S., Liu, Y., Fu, X., Cao, Y.,
  Zhai, W., and Zha, Z.-J.
\newblock Code plans, diffusion renders: Open-ended generative world modeling.
\newblock In \emph{ICLR}, 2027{\natexlab{b}}.

\bibitem[Fortin et~al.(2025)Fortin, Vernade, Kampf, and
  Reshi]{google2025geminiflashimage}
Fortin, A., Vernade, G., Kampf, K., and Reshi, A.
\newblock Introducing {Gemini 2.5 Flash Image}, our state-of-the-art image
  model.
\newblock In \emph{Google Developers Blog}, 2025.

\bibitem[Gao et~al.(2026)Gao, Zhao, Chen, Mamooler, Bhattacharya, Wu, Wakaki,
  Mitsufuji, Mi, Montariol, and Bosselut]{gao2026dynaview}
Gao, S., Zhao, H., Chen, Z., Mamooler, S., Bhattacharya, A.~R., Wu, Q., Wakaki,
  H., Mitsufuji, Y., Mi, L., Montariol, S., and Bosselut, A.
\newblock {DynaVieW}: Schema-guided world modeling for understanding
  hierarchical visual dynamics.
\newblock In \emph{ICML}, 2026.

\bibitem[Garcin et~al.(2026)Garcin, Walker, McDonagh, Pearce, Bilen, He, Wang,
  and Bian]{garcin2026persist}
Garcin, S., Walker, T., McDonagh, S., Pearce, T., Bilen, H., He, T., Wang, K.,
  and Bian, J.
\newblock Beyond pixel histories: World models with persistent {3D} state.
\newblock In \emph{ICML}, 2026.

\bibitem[Ge et~al.(2024)Ge, Huang, Zhou, Li, Wang, Tang, and
  Zhuang]{worldgpt2024}
Ge, Z., Huang, H., Zhou, M., Li, J., Wang, G., Tang, S., and Zhuang, Y.
\newblock {WorldGPT}: Empowering {LLM} as multimodal world model.
\newblock In \emph{ACM MM}, 2024.

\bibitem[Gong et~al.(2025)Gong, Hou, Li, Li, Lian, Liu, Liu, Liu, Lu, Shi, Sun,
  Tian, Tian, Wang, Wang, Wang, Wu, Wu, Xia, Xiao, Yang, Zhai, Zhang, Zhang,
  Zhang, Zhao, Yang, and Huang]{gong2025seedream}
Gong, L., Hou, X., Li, F., Li, L., Lian, X., Liu, F., Liu, L., Liu, W., Lu, W.,
  Shi, Y., Sun, S., Tian, Y., Tian, Z., Wang, P., Wang, X., Wang, Y., Wu, G.,
  Wu, J., Xia, X., Xiao, X., Yang, L., Zhai, Z., Zhang, X., Zhang, Q., Zhang,
  Y., Zhao, S., Yang, J., and Huang, W.
\newblock Seedream 2.0: A native {Chinese-English} bilingual image generation
  foundation model.
\newblock In \emph{arXiv:2503.07703}, 2025.

\bibitem[Guo et~al.(2025)Guo, Ye, He, Wu, Jiang, Pearce, and
  Bian]{guo2025mineworld}
Guo, J., Ye, Y., He, T., Wu, H., Jiang, Y., Pearce, T., and Bian, J.
\newblock {MineWorld}: A real-time and open-source interactive world model on
  {Minecraft}.
\newblock In \emph{arXiv:2504.08388}, 2025.

\bibitem[HaCohen et~al.(2026)HaCohen, Brazowski, Chiprut, Bitterman, Kvochko,
  Berkowitz, Shalem, Lifschitz, Moshe, Porat, Richardson, Shiran, Chachy,
  Chetboun, Finkelson, Kupchick, Zabari, Guetta, Kotler, Bibi, Gordon, Panet,
  Benita, Armon, Kulikov, Inger, Shiftan, Melumian, and
  Farbman]{hacohen2026ltx2}
HaCohen, Y., Brazowski, B., Chiprut, N., Bitterman, Y., Kvochko, A., Berkowitz,
  A., Shalem, D., Lifschitz, D., Moshe, D., Porat, E., Richardson, E., Shiran,
  G., Chachy, I., Chetboun, J., Finkelson, M., Kupchick, M., Zabari, N.,
  Guetta, N., Kotler, N., Bibi, O., Gordon, O., Panet, P., Benita, R., Armon,
  S., Kulikov, V., Inger, Y., Shiftan, Y., Melumian, Z., and Farbman, Z.
\newblock {LTX-2}: Efficient joint audio-visual foundation model.
\newblock In \emph{arXiv:2601.03233}, 2026.

\bibitem[Hadsell et~al.(2026)Hadsell, Rivas, and Qi]{hadsell2026genie4}
Hadsell, R., Rivas, D., and Qi, H.
\newblock {Genie 4}: A new generation of world simulation.
\newblock In \emph{Google DeepMind Blog}, 2026.

\bibitem[Hafner et~al.(2025)Hafner, Yan, and Lillicrap]{hafner2025dreamer4}
Hafner, D., Yan, W., and Lillicrap, T.
\newblock Training agents inside of scalable world models.
\newblock In \emph{arXiv:2509.24527}, 2025.

\bibitem[Han et~al.(2026{\natexlab{a}})Han, Tong, Fan, Chen, Torr, Kokkinos,
  and Lewis]{han2026physics}
Han, J., Tong, S., Fan, D., Chen, M., Torr, P., Kokkinos, F., and Lewis, M.
\newblock Towards physics of multimodal pretraining: Knowledge flow, modality
  synergy, early unification, and recipes.
\newblock In \emph{arXiv:2608.05000}, 2026{\natexlab{a}}.

\bibitem[Han et~al.(2026{\natexlab{b}})Han, Emad, Hall, Nguyen, Padthe,
  Robbins, Bar, Chen, Drozdzal, Elbayad, Hu, Li, Verbeek, Wang, Ghazvininejad,
  Zettlemoyer, and Dinan]{han2025tv2tv}
Han, X., Emad, Y., Hall, M., Nguyen, J., Padthe, K., Robbins, L., Bar, A.,
  Chen, D., Drozdzal, M., Elbayad, M., Hu, Y., Li, S.-W., Verbeek, J., Wang,
  X., Ghazvininejad, M., Zettlemoyer, L., and Dinan, E.
\newblock {TV2TV}: A unified framework for interleaved language and video
  generation.
\newblock In \emph{CVPR}, 2026{\natexlab{b}}.

\bibitem[He et~al.(2025)He, Peng, Liu, Wang, Zhang, Cui, Kang, Jiang, An, Ren,
  Xu, Guo, Gong, Wu, Li, Song, Liu, Li, and Zhou]{he2025matrixgame2}
He, X., Peng, C., Liu, Z., Wang, B., Zhang, Y., Cui, Q., Kang, F., Jiang, B.,
  An, M., Ren, Y., Xu, B., Guo, H.-X., Gong, K., Wu, S., Li, W., Song, X., Liu,
  Y., Li, Y., and Zhou, Y.
\newblock {Matrix-Game 2.0}: An open-source, real-time, and streaming
  interactive world model.
\newblock In \emph{arXiv:2508.13009}, 2025.

\bibitem[He et~al.(2026)He, Wang, Chen, Zhang, Zhang, Tang, Zheng, Xu, Cai,
  Chen, Qiao, Wan, and Wu]{he2026semanticforcing}
He, X., Wang, R., Chen, H., Zhang, J., Zhang, H., Tang, S., Zheng, C., Xu, Y.,
  Cai, M., Chen, L., Qiao, Y., Wan, P., and Wu, Z.
\newblock {Semantic Forcing}: Unfolding semantic evolution for streaming
  interactive video generation.
\newblock In \emph{arXiv:2611.41909}, 2026.

\bibitem[Heusel et~al.(2017)Heusel, Ramsauer, Unterthiner, Nessler, and
  Hochreiter]{heusel2017fid}
Heusel, M., Ramsauer, H., Unterthiner, T., Nessler, B., and Hochreiter, S.
\newblock {GANs} trained by a two time-scale update rule converge to a local
  {Nash} equilibrium.
\newblock In \emph{NeurIPS}, 2017.

\bibitem[Ho \& Salimans(2022)Ho and Salimans]{ho2022classifierfree}
Ho, J. and Salimans, T.
\newblock Classifier-free diffusion guidance.
\newblock In \emph{arXiv:2207.12598}, 2022.

\bibitem[Hong et~al.(2025)Hong, Mei, Ge, Xu, Zhou, Bi, Hold-Geoffroy, Roberts,
  Fisher, Shechtman, Sunkavalli, Liu, Li, and Tan]{hong2025relic}
Hong, Y., Mei, Y., Ge, C., Xu, Y., Zhou, Y., Bi, S., Hold-Geoffroy, Y.,
  Roberts, M., Fisher, M., Shechtman, E., Sunkavalli, K., Liu, F., Li, Z., and
  Tan, H.
\newblock {RELIC}: Interactive video world model with long-horizon memory.
\newblock In \emph{arXiv:2512.04040}, 2025.

\bibitem[Huang et~al.(2026{\natexlab{a}})Huang, Hu, Han, Shi, Tian, He, and
  Jiang]{huang2026memoryforcing}
Huang, J., Hu, X., Han, B., Shi, S., Tian, Z., He, T., and Jiang, L.
\newblock {Memory Forcing}: Spatio-temporal memory for long-horizon interactive
  video generation.
\newblock In \emph{NeurIPS}, 2026{\natexlab{a}}.

\bibitem[Huang et~al.(2026{\natexlab{b}})Huang, Wu, Shi, Wang, Feng, Yu, Liang,
  He, Xie, Liu, Zhou, Wang, Zhang, Ai, Zhong, Qi, Zhu, Li, Zhang, Zhang, Cheng,
  Huang, Zheng, Bao, Wang, Lin, and Bi]{huang2026wanstreamer}
Huang, L., Wu, Z.-F., Shi, Y., Wang, W., Feng, M., Yu, C., Liang, C., He, J.,
  Xie, C.-W., Liu, Y., Zhou, J., Wang, A., Zhang, B., Ai, B., Zhong, C., Qi,
  J., Zhu, K., Li, P., Zhang, P., Zhang, W., Cheng, X., Huang, Y., Zheng, Y.,
  Bao, Y., Wang, Y., Lin, Z., and Bi, Z.
\newblock Video = world + event stream.
\newblock In \emph{arXiv:2607.15038}, 2026{\natexlab{b}}.

\bibitem[Huang et~al.(2025)Huang, Li, He, Zhou, and
  Shechtman]{huang2025selfforcing}
Huang, X., Li, Z., He, G., Zhou, M., and Shechtman, E.
\newblock {Self Forcing}: Bridging the train-test gap in autoregressive video
  diffusion.
\newblock In \emph{NeurIPS}, 2025.

\bibitem[Huang et~al.(2024)Huang, Zheng, Gao, Tao, Wan, Zhang, Zhou, and
  Lu]{huang2024owl1}
Huang, Y., Zheng, W., Gao, Y., Tao, X., Wan, P., Zhang, D., Zhou, J., and Lu,
  J.
\newblock {Owl-1}: Omni world model for consistent long video generation.
\newblock In \emph{arXiv:2412.09600}, 2024.

\bibitem[Huang et~al.(2027)Huang, Lin, Lin, Huang, Yu, Niu, Yang, Liu, Chuang,
  Zhang, and Wang]{huang2026programmable}
Huang, Z.-H., Lin, G., Lin, J., Huang, Y.-C., Yu, R., Niu, M., Yang, S., Liu,
  Y.-L., Chuang, Y.-Y., Zhang, K., and Wang, Z.
\newblock Programmable world model.
\newblock In \emph{ICLR}, 2027.

\bibitem[{Ideogram AI}(2026)]{ideogram2026ideogram4}
{Ideogram AI}.
\newblock {Ideogram 4.0} technical details: Open model at the forefront of
  design.
\newblock In \emph{Ideogram Blog}, 2026.

\bibitem[Jacobs et~al.(2024)Jacobs, Tanaka, Zhang, Zhang, {Yazdani Aminabadi},
  Song, Rajbhandari, and He]{jacobs2024ulysses}
Jacobs, S.~A., Tanaka, M., Zhang, C., Zhang, M., {Yazdani Aminabadi}, R., Song,
  S.~L., Rajbhandari, S., and He, Y.
\newblock System optimizations for enabling training of extreme long sequence
  transformer models.
\newblock In \emph{PODC}, 2024.

\bibitem[{K2 Team} et~al.(2026){K2 Team}, Liu, Li, Ma, Moreno, Sahoo,
  Srivastava, Yurochkin, Abdine, Akhauri, Babu, Bellamy, Bhandari, Bouch,
  Bouhedja, Cao, Chamma, Chang, Chen, Chen, Cheng, Chickering, Diandaru,
  Dufraisse, Dwivedi, El~Bouardi, Fan, Fan, Gao, Genadi, Geuter,
  Guille-Escuret, Guo, Gupta, Han, Han, Hao, Hassan, He, Hee, Hestness, Huang,
  Huang, Jia, Jin, Kim, Kong, Laiyk, Leban, Ma, Maggs, Mohamed, Narra,
  Pangarkar, Pareja, Pham, Pimpalkhute, Ranjan, Rebrova, Ren, Rohatgi, Shang,
  She, Shi, Singh, Soboleva, Sreenivasan, Sun, Sun, Tan, Tang, Tang, Tao,
  Tupakula, Villmow, Wang, Wang, Wang, Wang, Wang, Wang, Wen, Wu, Xie, Xing,
  Yang, Yu, Zaman, Zhai, Zhan, Zhang, Zheng, Zhou, Zhuang, and
  Xing]{k2team2026k2horizon}
{K2 Team}, Liu, Z., Li, H., Ma, X., Moreno, A., Sahoo, S.~S., Srivastava,
  R.~K., Yurochkin, M., Abdine, H., Akhauri, Y., Babu, A., Bellamy, D.,
  Bhandari, J., Bouch, D., Bouhedja, W., Cao, W., Chamma, A., Chang, P.-C.,
  Chen, J., Chen, L., Cheng, Z., Chickering, K., Diandaru, R., Dufraisse, E.,
  Dwivedi, C., El~Bouardi, B., Fan, D., Fan, R., Gao, C., Genadi, R.~A.,
  Geuter, J., Guille-Escuret, C., Guo, W., Gupta, D., Han, S., Han, T., Hao,
  S., Hassan, B., He, G., Hee, M.~S., Hestness, J., Huang, Y., Huang, Y., Jia,
  H., Jin, L., Kim, J., Kong, L., Laiyk, N., Leban, A., Ma, L., Maggs, J.,
  Mohamed, A., Narra, M., Pangarkar, O., Pareja, A., Pham, K., Pimpalkhute, V.,
  Ranjan, N., Rebrova, E., Ren, H., Rohatgi, S., Shang, G., She, J., Shi, C.,
  Singh, A., Soboleva, D., Sreenivasan, K., Sun, S., Sun, Y., Tan, B., Tang,
  L., Tang, S., Tao, M., Tupakula, M., Villmow, M., Wang, H., Wang, H., Wang,
  R., Wang, Y., Wang, Y., Wang, Z., Wen, S., Wu, Y., Xie, A., Xing, A., Yang,
  M., Yu, S., Zaman, K., Zhai, Z., Zhan, H., Zhang, X., Zheng, A.~A., Zhou, Z.,
  Zhuang, R., and Xing, E.~P.
\newblock {K2-Horizon}: A frontier fleet of open source language models.
\newblock In \emph{arXiv:2611.21003}, 2026.

\bibitem[Katharopoulos et~al.(2020)Katharopoulos, Vyas, Pappas, and
  Fleuret]{katharopoulos2020transformers}
Katharopoulos, A., Vyas, A., Pappas, N., and Fleuret, F.
\newblock Transformers are {RNN}s: Fast autoregressive transformers with linear
  attention.
\newblock In \emph{ICML}, 2020.

\bibitem[Khan et~al.(2026)Khan, Prasad, Stengel-Eskin, Cho, and
  Bansal]{khan2026onelife}
Khan, Z., Prasad, A., Stengel-Eskin, E., Cho, J., and Bansal, M.
\newblock One life to learn: Inferring symbolic world models for stochastic
  environments from unguided exploration.
\newblock In \emph{ICLR}, 2026.

\bibitem[Kong et~al.(2024)Kong, Tian, Zhang, Min, Dai, Zhou, Xiong, Li, Wu,
  Zhang, Wu, Lin, Yuan, Long, Wang, Wang, Li, Huang, Yang, Tan, Wang, Song,
  Bai, Wu, Xue, Wang, Wang, Liu, Li, Li, Wang, Yu, Deng, Li, Chen, Cui, Peng,
  Yu, He, Xu, Zhou, Xu, Tao, Lu, Liu, Zhou, Wang, Yang, Wang, Liu, Jiang, and
  Zhong]{kong2024hunyuanvideo}
Kong, W., Tian, Q., Zhang, Z., Min, R., Dai, Z., Zhou, J., Xiong, J., Li, X.,
  Wu, B., Zhang, J., Wu, K., Lin, Q., Yuan, J., Long, Y., Wang, A., Wang, A.,
  Li, C., Huang, D., Yang, F., Tan, H., Wang, H., Song, J., Bai, J., Wu, J.,
  Xue, J., Wang, J., Wang, K., Liu, M., Li, P., Li, S., Wang, W., Yu, W., Deng,
  X., Li, Y., Chen, Y., Cui, Y., Peng, Y., Yu, Z., He, Z., Xu, Z., Zhou, Z.,
  Xu, Z., Tao, Y., Lu, Q., Liu, S., Zhou, D., Wang, H., Yang, Y., Wang, D.,
  Liu, Y., Jiang, J., and Zhong, C.
\newblock {HunyuanVideo}: A systematic framework for large video generative
  models.
\newblock In \emph{arXiv:2412.03603}, 2024.

\bibitem[Lehrach et~al.(2026)Lehrach, Hennes, L{\'a}zaro-Gredilla, Lou,
  Wendelken, Li, Dedieu, Lanctot, Iscen, Schultz, Chiam, Gemp, Zielinski,
  Singh, and Murphy]{lehrach2026codeworldmodels}
Lehrach, W., Hennes, D., L{\'a}zaro-Gredilla, M., Lou, X., Wendelken, C., Li,
  Z., Dedieu, A., Lanctot, M., Iscen, A., Schultz, J., Chiam, M., Gemp, I.,
  Zielinski, P., Singh, S., and Murphy, K.~P.
\newblock Code world models for general game playing.
\newblock In \emph{ICLR}, 2026.

\bibitem[Li et~al.(2025)Li, Gao, Sadigh, and Song]{li2025uva}
Li, S., Gao, Y., Sadigh, D., and Song, S.
\newblock Unified video action model.
\newblock In \emph{RSS}, 2025.

\bibitem[Li et~al.(2026{\natexlab{a}})Li, Zhang, Sun, Luo, Lin, Jin, Lang,
  Fang, Hong, Liu, Tian, Feng, Su, Du, Huang, Chen, Chen, Fang, Cheng, Wang,
  Wu, Wu, Chen, Huang, Zhang, Li, Wu, Chen, Lan, Wang, Zhang, Xie, Wu, Huang,
  Ma, Zhang, Gu, Lin, Deng, Ding, Zhang, and Lam]{li2026generativerenderers}
Li, X., Zhang, L., Sun, T., Luo, S., Lin, L., Jin, Y., Lang, Z., Fang, G.,
  Hong, H., Liu, X., Tian, Y., Feng, C., Su, Y., Du, E., Huang, S., Chen, Y.,
  Chen, J., Fang, J., Cheng, K., Wang, H., Wu, X., Wu, J., Chen, H., Huang, Y.,
  Zhang, Z., Li, S., Wu, D., Chen, H., Lan, D., Wang, Y., Zhang, T., Xie, W.,
  Wu, S., Huang, Y., Ma, Y., Zhang, S., Gu, Y., Lin, K.~Q., Deng, Z., Ding, F.,
  Zhang, L., and Lam, W.
\newblock Video models as generative renderers: Foundations, interfaces,
  systems, and beyond.
\newblock In \emph{arXiv:2612.02428}, 2026{\natexlab{a}}.

\bibitem[Li et~al.(2026{\natexlab{b}})Li, Wu, Liu, Duan, Xiao, Liao, Tian, and
  Wu]{li2026codeworldmodels}
Li, Y., Wu, Z., Liu, J., Duan, H., Xiao, J., Liao, R., Tian, Y., and Wu, H.
\newblock Code world models: Architectures, capabilities, and evaluation.
\newblock In \emph{arXiv:2612.01249}, 2026{\natexlab{b}}.

\bibitem[Li et~al.(2026{\natexlab{c}})Li, Liao, and Zhu]{li2026recursive}
Li, Z., Liao, Y., and Zhu, B.
\newblock Recursive code world models: Building complex worlds through
  recursive scene programs.
\newblock In \emph{arXiv:2609.11499}, 2026{\natexlab{c}}.

\bibitem[Liang et~al.(2025)Liang, Yu, Luo, Iyer, Dong, Zhou, Ghosh, Lewis, Yih,
  Zettlemoyer, and Lin]{liang2024mixture}
Liang, W., Yu, L., Luo, L., Iyer, S., Dong, N., Zhou, C., Ghosh, G., Lewis, M.,
  Yih, W.-t., Zettlemoyer, L., and Lin, X.~V.
\newblock {Mixture-of-Transformers}: A sparse and scalable architecture for
  multi-modal foundation models.
\newblock In \emph{TMLR}, 2025.

\bibitem[Liao et~al.(2025)Liao, Liu, Wang, Luo, Zhang, Zhao, Wu, Li, Tian, and
  Huang]{liao2025mogao}
Liao, C., Liu, L., Wang, X., Luo, Z., Zhang, X., Zhao, W., Wu, J., Li, L.,
  Tian, Z., and Huang, W.
\newblock {Mogao}: An omni foundation model for interleaved multi-modal
  generation.
\newblock In \emph{arXiv:2505.05472}, 2025.

\bibitem[Lin et~al.(2026)Lin, Tang, Zheng, Jiang, Liu, Li, Chen, Chen, Huang,
  Zhuo, Yang, Ou, Chen, and Mu]{lin2026regen}
Lin, C., Tang, Y., Zheng, W., Jiang, E., Liu, Z., Li, M., Chen, M., Chen, X.,
  Huang, S., Zhuo, J., Yang, Z., Ou, J., Chen, R., and Mu, Y.
\newblock {ReGen}: Agentic video world modeling with synergized reasoning and
  generation.
\newblock In \emph{NeurIPS}, 2026.

\bibitem[Lin et~al.(2024{\natexlab{a}})Lin, Zala, Cho, and
  Bansal]{lin2024videodirectorgpt}
Lin, H., Zala, A., Cho, J., and Bansal, M.
\newblock {VideoDirectorGPT}: Consistent multi-scene video generation via
  {LLM}-guided planning.
\newblock In \emph{COLM}, 2024{\natexlab{a}}.

\bibitem[Lin et~al.(2024{\natexlab{b}})Lin, Shrivastava, Luo, Iyer, Lewis,
  Ghosh, Zettlemoyer, and Aghajanyan]{lin2024moma}
Lin, X.~V., Shrivastava, A., Luo, L., Iyer, S., Lewis, M., Ghosh, G.,
  Zettlemoyer, L., and Aghajanyan, A.
\newblock {MoMa}: Efficient early-fusion pre-training with mixture of
  modality-aware experts.
\newblock In \emph{arXiv:2407.21770}, 2024{\natexlab{b}}.

\bibitem[Liu et~al.(2024)Liu, Akhgari, Visheratin, Kamko, Xu, Shrirao, Lambert,
  Souza, Doshi, and Li]{liu2024playground}
Liu, B., Akhgari, E., Visheratin, A., Kamko, A., Xu, L., Shrirao, S., Lambert,
  C., Souza, J., Doshi, S., and Li, D.
\newblock {Playground v3}: Improving text-to-image alignment with deep-fusion
  large language models.
\newblock In \emph{arXiv:2409.10695}, 2024.

\bibitem[Liu et~al.(2026{\natexlab{a}})Liu, Hu, Xu, Shan, and
  Lu]{liu2026rollingforcing}
Liu, K., Hu, W., Xu, J., Shan, Y., and Lu, S.
\newblock {Rolling Forcing}: Autoregressive long video diffusion in real time.
\newblock In \emph{ICLR}, 2026{\natexlab{a}}.

\bibitem[Liu et~al.(2026{\natexlab{b}})Liu, Yang, Huang, Wang, Han, and
  Chen]{liu2026agenticlonglive}
Liu, S., Yang, S., Huang, W., Wang, L., Han, S., and Chen, Y.
\newblock {Agentic LongLive}: Asynchronous agentic memory for long video
  generation.
\newblock In \emph{arXiv:2611.34907}, 2026{\natexlab{b}}.

\bibitem[Liu et~al.(2026{\natexlab{c}})Liu, Ren, Huang, Chen, Li, Chen, Ji, He,
  Schult, Zeng, Xiang, Chen, Luo, Zettlemoyer, and Cong]{liu2026tuna2}
Liu, Z., Ren, W., Huang, X., Chen, S., Li, T., Chen, M., Ji, Y., He, S.,
  Schult, J., Zeng, B., Xiang, T., Chen, W., Luo, P., Zettlemoyer, L., and
  Cong, Y.
\newblock {Tuna-2}: Pixel embeddings beat vision encoders for multimodal
  understanding and generation.
\newblock In \emph{NeurIPS}, 2026{\natexlab{c}}.

\bibitem[Lu et~al.(2027)Lu, Zhu, Shi, Cai, Tang, Chen, Ren, Cao, Tang, Zhang,
  Dai, and Ju]{lu2027wrbench}
Lu, J., Zhu, D., Shi, H., Cai, L., Tang, G., Chen, Y., Ren, X., Cao, J., Tang,
  D., Zhang, Y., Dai, Y., and Ju, X.
\newblock Current world models lack a persistent state core.
\newblock In \emph{AAAI}, 2027.

\bibitem[Ma et~al.(2025)Ma, Liu, Chen, Liu, Wu, Wu, Pan, Xie, Zhang, Yu, Zhao,
  Wang, Liu, and Ruan]{ma2024janusflow}
Ma, Y., Liu, X., Chen, X., Liu, W., Wu, C., Wu, Z., Pan, Z., Xie, Z., Zhang,
  H., Yu, X., Zhao, L., Wang, Y., Liu, J., and Ruan, C.
\newblock {JanusFlow}: Harmonizing autoregression and rectified flow for
  unified multimodal understanding and generation.
\newblock In \emph{CVPR}, 2025.

\bibitem[Ma et~al.(2026)Ma, Liufu, and Gkioxari]{ma2026stevobench}
Ma, Z., Liufu, M., and Gkioxari, G.
\newblock Out of sight, out of mind? {Evaluating} state evolution in video
  world models.
\newblock In \emph{ECCV}, 2026.

\bibitem[Marti~Monso et~al.(2026)Marti~Monso, Sacco, and
  Hu]{marti2026opendreamer}
Marti~Monso, D., Sacco, F., and Hu, E.
\newblock {Open Dreamer}: How to train a frontier-level world model.
\newblock In \emph{Zenodo}, 2026.

\bibitem[Miao et~al.(2026)Miao, Zhang, Xu, Yu, Tang, Chu, Shen, and
  Lin]{stateagent2026}
Miao, Y., Zhang, P., Xu, C., Yu, M., Tang, J., Chu, X., Shen, C., and Lin, C.
\newblock Do video generators track the world across segments? {A} benchmark
  and method for world-state reasoning in video continuation.
\newblock In \emph{arXiv:2609.03673}, 2026.

\bibitem[Michel et~al.(2026)Michel, Savva, Lu, Waiwitlikhit, Meehan, Mishra,
  Gikalo, Poddar, Lu, and Xie]{michel2026solaris}
Michel, O., Savva, G., Lu, D., Waiwitlikhit, S., Meehan, T., Mishra, D.~P.,
  Gikalo, E., Poddar, S., Lu, J., and Xie, S.
\newblock {Solaris}: Building a multiplayer video world model in {Minecraft}.
\newblock In \emph{NeurIPS}, 2026.

\bibitem[{MiniMax}(2026)]{minimax2026h3}
{MiniMax}.
\newblock {MiniMax H3}.
\newblock In \emph{Hugging Face}, 2026.

\bibitem[{NVIDIA} et~al.(2025){NVIDIA}, Ali, Bai, Bala, Balaji, Blakeman, Cai,
  Cao, Cao, Cha, Chao, Chattopadhyay, Chen, Chen, Chen, Cheng, Cui, Diamond,
  Ding, Fan, Fan, Feng, Ferroni, Fidler, Fu, Gao, Ge, Gu, Gupta, Gururani,
  El~Hanafi, Hassani, Hao, Huffman, Jang, Jannaty, Kautz, Lam, Li, Li, Liao,
  Lin, Lin, Lin, Ling, Liu, Liu, Lu, Luo, Ma, Mao, Mo, Nah, Narang, Panaskar,
  Pavao, Pham, Ramezanali, Reda, Reed, Ren, Shao, Shen, Shi, Song, Stefaniak,
  Sun, Tang, Tasmeen, Tchapmi, Tseng, Varghese, Wang, Wang, Wang, Wang, Wang,
  Wei, Xu, Yang, Yang, Ye, Ye, Zeng, Zhang, Zhang, Zheng, Zhu, and
  Zhu]{nvidia2025cosmospredict25}
{NVIDIA}, Ali, A., Bai, J., Bala, M., Balaji, Y., Blakeman, A., Cai, T., Cao,
  J., Cao, T., Cha, E., Chao, Y.-W., Chattopadhyay, P., Chen, M., Chen, Y.,
  Chen, Y., Cheng, S., Cui, Y., Diamond, J., Ding, Y., Fan, J., Fan, L., Feng,
  L., Ferroni, F., Fidler, S., Fu, X., Gao, R., Ge, Y., Gu, J., Gupta, A.,
  Gururani, S., El~Hanafi, I., Hassani, A., Hao, Z., Huffman, J., Jang, J.,
  Jannaty, P., Kautz, J., Lam, G., Li, X., Li, Z., Liao, M., Lin, C.-H., Lin,
  T.-Y., Lin, Y.-C., Ling, H., Liu, M.-Y., Liu, X., Lu, Y., Luo, A., Ma, Q.,
  Mao, H., Mo, K., Nah, S., Narang, Y., Panaskar, A., Pavao, L., Pham, T.,
  Ramezanali, M., Reda, F., Reed, S., Ren, X., Shao, H., Shen, Y., Shi, S.,
  Song, S., Stefaniak, B., Sun, S., Tang, S., Tasmeen, S., Tchapmi, L., Tseng,
  W.-C., Varghese, J., Wang, A.~Z., Wang, H., Wang, H., Wang, H., Wang, T.-C.,
  Wei, F., Xu, J., Yang, D., Yang, X., Ye, H., Ye, S., Zeng, X., Zhang, J.,
  Zhang, Q., Zheng, K., Zhu, A., and Zhu, Y.
\newblock World simulation with video foundation models for physical {AI}.
\newblock In \emph{arXiv:2511.00062}, 2025.

\bibitem[{NVIDIA} et~al.(2026){NVIDIA}, {Aditi}, Agarwal, Ali, Allen, Antolini,
  Aubame, Azzolini, Bai, Bala, Balaji, Bapst, Basant, Beladiya, Bhat, Bhat,
  Blick, Brighella, Cai, Cai, Cameracci, Cao, Cao, Carlson, Casanova, Chang,
  Chang, Chao, Chattopadhyay, Chaudhari, Chen, Chen, Chen, Chen, Chen, Chen,
  Chen, Cheng, Cheng, Chia, Choi, Chung, Cong, Cui, Dadela, Dadhich, Dai, Daw,
  Degirmenci, Del~Monte, Denomme, Dharur, Di~Lucca, Ding, Ding, Ding, Dong,
  Drumheller, Du, Dzhumamuratova, Efitorov, Eghbalzadeh, Eigbe, El~Hanafi,
  Eslami, Falk, Fan, Fan, Fasale, Fefilatyev, Feng, Ferroni, Fidler, Fu, Fugro,
  Gaikwad, Galda, Gao, Gao, Ge, Ghosh, Goel, Goel, Gokul, Govindaraju, Gu,
  Guerrero, Guo, Gupta, Gururani, Hadfield, Han, Handa, Hao, Harrim, Hassani,
  Hayes-Roth, He, Helvig, Hogg, Huang, Huang, Huang, Huang, Huffman, Hutchins,
  Indupuru, Ivanovic, Jain, Jang, Ji, Jian, Jiang, Jin, Joshi, Joshi, Joshi,
  Ju, Jung, Kang, Kassekert, Kautz, Khetan, Kiczka, Kierat, Kim, Kim, Kim,
  Kong, Kong, Kong, Kornuta, Krivov, Kuang, Kumar, Kuo, Kurian, Kutak,
  Lafleche, Lahkar, Laymoun, Lee, Lee, Leone, Li, Li, Li, Li, Li, Li, Li, Li,
  Li, Li, Li, Li, Liang, Liao, Lin, Lin, Liu, Liu, Liu, Lu, Lu, Luo, Luo, Luo,
  Lyu, Ma, Ma, Ma, Majchrowski, Marcoux, Martin, Miao, Mirzaei, Misra, Mo,
  Mohsin, Moon, Morkisz, Motiian, Motkov, Nah, Narang, Narayanan, Ngazimbi,
  Ouyang, Pachori, Page, Pang, Park, Patekar, Patwary, Pavone, Pham, Ping,
  Pouya, Prabhumoye, Praveen, Qu, Rabeti, Ramezanali, Reeb, Ren, Rumley, Rymer,
  Saito, Seol, Shao, Shekdar, Shen, Shi, Shi, Shi, Shih, Shoeybi, Sieniawski,
  Song, Sotelo, Sotoodeh, Srinivasa, Srinivasakumar, Stefaniak, Steiger, Sun,
  Tang, Tang, Tang, Tang, Tavakkoli, Ting, Tomala, Tseng, Varghese, Vasilev,
  Volk, Wagwani, Waleffe, Wang, Wang, Wang, Wang, Wang, Wang, Wang, Wang, Wang,
  Watve, Wehr, Wei, Weng, Wu, Wu, Xia, Xiao, Xiao, Xie, Xu, Xu, Xu, Xu, Xu, Xu,
  Yang, Yang, Yang, Yang, Yang, Yang, You, Yu, Yuan, Yuen, Zeng, Zeren, Zha,
  Zhang, Zhang, Zhang, Zhang, Zhang, Zhang, Zhang, Zhang, Zhao, Zhao,
  Zhautouskaya, Zhou, Zhou, Zhu, Zhu, Zhylko, and Zolkowski]{nvidia2026cosmos3}
{NVIDIA}, {Aditi}, Agarwal, N., Ali, A., Allen, J., Antolini, M., Aubame, A.,
  Azzolini, A., Bai, J., Bala, M., Balaji, Y., Bapst, J., Basant, A., Beladiya,
  M., Bhat, M.~Q., Bhat, Z.~P., Blick, D., Brighella, V., Cai, H., Cai, T.,
  Cameracci, E., Cao, J., Cao, Y., Carlson, M., Casanova, C., Chang, T.-Y.,
  Chang, Y., Chao, Y.-W., Chattopadhyay, P., Chaudhari, R., Chen, C.-Y., Chen,
  J., Chen, K., Chen, Q., Chen, W., Chen, X., Chen, Y., Cheng, A.-C., Cheng,
  C., Chia, X., Choi, J., Chung, C., Cong, W., Cui, Y., Dadela, M., Dadhich,
  N., Dai, W., Daw, J., Degirmenci, A., Del~Monte, R.~V., Denomme, R., Dharur,
  S., Di~Lucca, M., Ding, K., Ding, W., Ding, Y., Dong, Y., Drumheller, N., Du,
  Y., Dzhumamuratova, A., Efitorov, A., Eghbalzadeh, H., Eigbe, N., El~Hanafi,
  I., Eslami, H., Falk, B., Fan, J., Fan, J., Fasale, A., Fefilatyev, S., Feng,
  L., Ferroni, F., Fidler, S., Fu, X., Fugro, V., Gaikwad, P., Galda, T., Gao,
  K., Gao, Y., Ge, W., Ghosh, S., Goel, A., Goel, V., Gokul, A., Govindaraju,
  R., Gu, J., Guerrero, M., Guo, E., Gupta, A., Gururani, S., Hadfield, H.,
  Han, S., Handa, A., Hao, Z., Harrim, M., Hassani, A., Hayes-Roth, N., He, Y.,
  Helvig, C., Hogg, C., Huang, M., Huang, M., Huang, S., Huang, Y., Huffman,
  J., Hutchins, D., Indupuru, S., Ivanovic, B., Jain, A., Jang, J., Ji, R.,
  Jian, Y., Jiang, D., Jin, J., Joshi, A., Joshi, N., Joshi, P., Ju, A., Jung,
  J., Kang, W., Kassekert, S., Kautz, J., Khetan, A., Kiczka, J., Kierat, S.,
  Kim, G., Kim, K., Kim, S., Kong, K., Kong, X., Kong, Z., Kornuta, T., Krivov,
  E., Kuang, H., Kumar, S., Kuo, C.-W., Kurian, G., Kutak, W., Lafleche, J.,
  Lahkar, H., Laymoun, O., Lee, J., Lee, S., Leone, G., Li, B., Li, F., Li, J.,
  Li, J., Li, L., Li, P., Li, S., Li, T., Li, X., Li, X., Li, Z., Li, Z.,
  Liang, H., Liao, M., Lin, C.-H., Lin, T.-Y., Liu, M.-Y., Liu, S., Liu, Z.,
  Lu, H.~L., Lu, X., Luo, A., Luo, R., Luo, W., Lyu, J., Ma, M.~D., Ma, N., Ma,
  Q., Majchrowski, D., Marcoux, L., Martin, M., Miao, Q., Mirzaei, A., Misra,
  S., Mo, K., Mohsin, D., Moon, H., Morkisz, P., Motiian, S., Motkov, K., Nah,
  S., Narang, Y., Narayanan, D., Ngazimbi, T., Ouyang, J., Pachori, S., Page,
  D., Pang, Y., Park, S., Patekar, M., Patwary, M., Pavone, M., Pham, T., Ping,
  W., Pouya, S., Prabhumoye, S., Praveen, V., Qu, D., Rabeti, H., Ramezanali,
  M., Reeb, M., Ren, X., Rumley, K., Rymer, W., Saito, J., Seol, Y., Shao, J.,
  Shekdar, P., Shen, T., Shi, H., Shi, M., Shi, S., Shih, K., Shoeybi, M.,
  Sieniawski, M., Song, S., Sotelo, A., Sotoodeh, A., Srinivasa, S.,
  Srinivasakumar, V., Stefaniak, B., Steiger, R.~H., Sun, S., Tang, J., Tang,
  S., Tang, Y., Tang, Y., Tavakkoli, T., Ting, K., Tomala, K., Tseng, W.-C.,
  Varghese, J., Vasilev, S., Volk, T., Wagwani, R., Waleffe, R., Wang, A.~Z.,
  Wang, B., Wang, H., Wang, Q., Wang, S., Wang, S., Wang, T.-C., Wang, Y.,
  Wang, Y., Watve, R., Wehr, D., Wei, F., Weng, X., Wu, J.~Z., Wu, K., Xia, H.,
  Xiao, S., Xiao, T., Xie, K., Xu, D., Xu, J., Xu, M., Xu, R., Xu, X., Xu, Y.,
  Yang, D., Yang, D., Yang, H., Yang, X., Yang, X., Yang, Y., You, Y., Yu, Z.,
  Yuan, H., Yuen, S., Zeng, X., Zeren, P., Zha, C., Zhang, H., Zhang, J.,
  Zhang, J., Zhang, L., Zhang, P., Zhang, S., Zhang, X., Zhang, Z., Zhao, A.,
  Zhao, Y., Zhautouskaya, Y., Zhou, C., Zhou, F., Zhu, S., Zhu, Y., Zhylko, D.,
  and Zolkowski, A.
\newblock {Cosmos 3}: Omnimodal world models for physical {AI}.
\newblock In \emph{arXiv:2606.02800}, 2026.

\bibitem[{OpenAI}(2025)]{openai2025gpt4oimage}
{OpenAI}.
\newblock Introducing 4o image generation.
\newblock In \emph{OpenAI}, 2025.

\bibitem[{PAN Team} et~al.(2025){PAN Team}, Liu, Gu, Deng, Liu, Feng, Gao, Hu,
  Huang, Yang, Zhou, Xiang, Hu, Liu, and Xing]{pan2025}
{PAN Team}, Liu, Z., Gu, Y., Deng, M., Liu, G., Feng, Z., Gao, Q., Hu, Y.,
  Huang, B., Yang, Y., Zhou, K., Xiang, J., Hu, Z., Liu, Z., and Xing, E.~P.
\newblock {PAN}: A world model for general, actionable, and long-horizon world
  simulation.
\newblock In \emph{arXiv:2511.09057}, 2025.

\bibitem[{PAN Team} et~al.(2026){PAN Team}, Chen, Deng, Feng, Gu, Gwilliam,
  Liu, Xu, Xu, Caffee, Gao, Guo, Han, He, Hu, Huo, Lai, Liang, Liao, Lin, Liu,
  Patwari, Pham, Qazi, Su, Udhayanan, Yang, Yu, Zha, Liu, and
  Xing]{pan2026pan2}
{PAN Team}, Chen, J., Deng, M., Feng, Z., Gu, Y., Gwilliam, M., Liu, G., Xu,
  H., Xu, Z., Caffee, B., Gao, X., Guo, Y., Han, L., He, G., Hu, Y., Huo, M.,
  Lai, J., Liang, X., Liao, T., Lin, W., Liu, Z., Patwari, K., Pham, P., Qazi,
  M.~A., Su, J., Udhayanan, P., Yang, D., Yu, T., Zha, Y., Liu, Z., and Xing,
  E.~P.
\newblock {PAN 2}: Joint conceptual and perceptual modeling enables world
  simulation and simulative reasoning.
\newblock In \emph{arXiv:2611.38268}, 2026.

\bibitem[Piriyakulkij et~al.(2025)Piriyakulkij, Liang, Tang, Weller, Kryven,
  and Ellis]{piriyakulkij2025poeworld}
Piriyakulkij, W.~T., Liang, Y., Tang, H., Weller, A., Kryven, M., and Ellis, K.
\newblock {PoE-World}: Compositional world modeling with products of
  programmatic experts.
\newblock In \emph{NeurIPS}, 2025.

\bibitem[Po et~al.(2025)Po, Nitzan, Zhang, Chen, Dao, Shechtman, Wetzstein, and
  Huang]{po2025longcontext}
Po, R., Nitzan, Y., Zhang, R., Chen, B., Dao, T., Shechtman, E., Wetzstein, G.,
  and Huang, X.
\newblock Long-context state-space video world models.
\newblock In \emph{ICCV}, 2025.

\bibitem[Polyak et~al.(2024)Polyak, Zohar, Brown, Tjandra, Sinha, Lee, Vyas,
  Shi, Ma, Chuang, Yan, Choudhary, Wang, Sethi, Pang, Ma, Misra, Hou, Wang,
  Jagadeesh, Li, Zhang, Singh, Williamson, Le, Yu, Singh, Zhang, Vajda, Duval,
  Girdhar, Sumbaly, Rambhatla, Tsai, Azadi, Datta, Chen, Bell, Ramaswamy,
  Sheynin, Bhattacharya, Motwani, Xu, Li, Hou, Hsu, Yin, Dai, Taigman, Luo,
  Liu, Wu, Zhao, Kirstain, He, He, Pumarola, Thabet, Sanakoyeu, Mallya, Guo,
  Araya, Kerr, Wood, Liu, Peng, Vengertsev, Sch{\"o}nfeld, Blanchard,
  Juefei-Xu, Nord, Liang, Hoffman, Kohler, Fire, Sivakumar, Chen, Yu, Gao,
  Georgopoulos, Moritz, Sampson, Li, Parmeggiani, Fine, Fowler, Petrovic, and
  Du]{polyak2024moviegen}
Polyak, A., Zohar, A., Brown, A., Tjandra, A., Sinha, A., Lee, A., Vyas, A.,
  Shi, B., Ma, C.-Y., Chuang, C.-Y., Yan, D., Choudhary, D., Wang, D., Sethi,
  G., Pang, G., Ma, H., Misra, I., Hou, J., Wang, J., Jagadeesh, K., Li, K.,
  Zhang, L., Singh, M., Williamson, M., Le, M., Yu, M., Singh, M.~K., Zhang,
  P., Vajda, P., Duval, Q., Girdhar, R., Sumbaly, R., Rambhatla, S.~S., Tsai,
  S., Azadi, S., Datta, S., Chen, S., Bell, S., Ramaswamy, S., Sheynin, S.,
  Bhattacharya, S., Motwani, S., Xu, T., Li, T., Hou, T., Hsu, W.-N., Yin, X.,
  Dai, X., Taigman, Y., Luo, Y., Liu, Y.-C., Wu, Y.-C., Zhao, Y., Kirstain, Y.,
  He, Z., He, Z., Pumarola, A., Thabet, A., Sanakoyeu, A., Mallya, A., Guo, B.,
  Araya, B., Kerr, B., Wood, C., Liu, C., Peng, C., Vengertsev, D.,
  Sch{\"o}nfeld, E., Blanchard, E., Juefei-Xu, F., Nord, F., Liang, J.,
  Hoffman, J., Kohler, J., Fire, K., Sivakumar, K., Chen, L., Yu, L., Gao, L.,
  Georgopoulos, M., Moritz, R., Sampson, S.~K., Li, S., Parmeggiani, S., Fine,
  S., Fowler, T., Petrovic, V., and Du, Y.
\newblock {Movie Gen}: A cast of media foundation models.
\newblock In \emph{arXiv:2410.13720}, 2024.

\bibitem[Pondaven et~al.(2026)Pondaven, Seidenschwarz, Srinivasan, Torr, Hawke,
  Pizzati, and Allardice]{pondaven2026atlas}
Pondaven, A., Seidenschwarz, J., Srinivasan, S., Torr, P., Hawke, J., Pizzati,
  F., and Allardice, J.
\newblock {Atlas}: Persistent spatial memory for map-grounded world generation.
\newblock In \emph{arXiv:2612.35528}, 2026.

\bibitem[{Qwen Team}(2026)]{qwen2026qwen38}
{Qwen Team}.
\newblock {Qwen3.8-27B}.
\newblock In \emph{Hugging Face}, 2026.

\bibitem[Radford et~al.(2021)Radford, Kim, Hallacy, Ramesh, Goh, Agarwal,
  Sastry, Askell, Mishkin, Clark, Krueger, and Sutskever]{radford2021clip}
Radford, A., Kim, J.~W., Hallacy, C., Ramesh, A., Goh, G., Agarwal, S., Sastry,
  G., Askell, A., Mishkin, P., Clark, J., Krueger, G., and Sutskever, I.
\newblock Learning transferable visual models from natural language
  supervision.
\newblock In \emph{ICML}, 2021.

\bibitem[Raffel et~al.(2020)Raffel, Shazeer, Roberts, Lee, Narang, Matena,
  Zhou, Li, and Liu]{raffel2020t5}
Raffel, C., Shazeer, N., Roberts, A., Lee, K., Narang, S., Matena, M., Zhou,
  Y., Li, W., and Liu, P.~J.
\newblock Exploring the limits of transfer learning with a unified text-to-text
  transformer.
\newblock In \emph{JMLR}, 2020.

\bibitem[{Robbyant Team} et~al.(2026){Robbyant Team}, Gao, Wang, Zeng, Zhu,
  Cheng, Li, Wang, Xu, Ma, Chen, Liu, Cheng, Yao, Zhu, Meng, Zheng, Bai, Chen,
  Shen, Yu, Zhu, Shen, and Ouyang]{robbyant2026lingbotworld}
{Robbyant Team}, Gao, Z., Wang, Q., Zeng, Y., Zhu, J., Cheng, K.~L., Li, Y.,
  Wang, H., Xu, Y., Ma, S., Chen, Y., Liu, J., Cheng, Y., Yao, Y., Zhu, J.,
  Meng, Y., Zheng, K., Bai, Q., Chen, J., Shen, Z., Yu, Y., Zhu, X., Shen, Y.,
  and Ouyang, H.
\newblock Advancing open-source world models.
\newblock In \emph{arXiv:2601.20540}, 2026.

\bibitem[Rodionov(2026)]{rodionov2026executable}
Rodionov, S.
\newblock Executable world models for {ARC-AGI-3} in the era of coding agents.
\newblock In \emph{AGI}, 2026.

\bibitem[Rombach \& Esser(2022)Rombach and Esser]{rombach2022sdmodelcard}
Rombach, R. and Esser, P.
\newblock {Stable Diffusion} v1-4 model card.
\newblock In \emph{Hugging Face}, 2022.

\bibitem[Saharia et~al.(2022)Saharia, Chan, Saxena, Li, Whang, Denton,
  Seyed~Ghasemipour, Ayan, Mahdavi, Gontijo-Lopes, Salimans, Ho, Fleet, and
  Norouzi]{saharia2022photorealistic}
Saharia, C., Chan, W., Saxena, S., Li, L., Whang, J., Denton, E.,
  Seyed~Ghasemipour, S.~K., Ayan, B.~K., Mahdavi, S.~S., Gontijo-Lopes, R.,
  Salimans, T., Ho, J., Fleet, D.~J., and Norouzi, M.
\newblock Photorealistic text-to-image diffusion models with deep language
  understanding.
\newblock In \emph{NeurIPS}, 2022.

\bibitem[Shang et~al.(2027)Shang, Wang, Gao, Chen, Tan, Fan, and
  Zhang]{phizero2026}
Shang, S., Wang, Y., Gao, R., Chen, X., Tan, T., Fan, L., and Zhang, Z.
\newblock {PhiZero}: A world model built around physical language.
\newblock In \emph{ICLR}, 2027.

\bibitem[Shi et~al.(2025)Shi, Han, Zhou, Liang, Lin, Zettlemoyer, and
  Yu]{shi2025lmfusion}
Shi, W., Han, X., Zhou, C., Liang, W., Lin, X.~V., Zettlemoyer, L., and Yu, L.
\newblock {LMFusion}: Adapting pretrained language models for multimodal
  generation.
\newblock In \emph{NeurIPS}, 2025.

\bibitem[Shi et~al.(2026)Shi, Dong, Ding, Wang, Zhu, Zhou, Liu, Tian, Wang,
  Wang, Liu, Zeng, Chen, Wang, Zhang, Chen, Tong, Li, Liu, Wang, Yang, Zhang,
  Wan, Zhang, and Liu]{shi2026realunify}
Shi, Y., Dong, Y., Ding, Y., Wang, Y., Zhu, X., Zhou, S., Liu, W., Tian, H.,
  Wang, R., Wang, H., Liu, Z., Zeng, B., Chen, R., Wang, Q., Zhang, Z., Chen,
  X., Tong, C., Li, B., Liu, Q., Wang, H., Yang, W., Zhang, Y., Wan, P., Zhang,
  Y.-F., and Liu, Z.
\newblock {RealUnify}: Do unified models truly benefit from unification? {A}
  comprehensive benchmark.
\newblock In \emph{CVPR}, 2026.

\bibitem[Shin et~al.(2027)Shin, Hong, Park, and Huang]{shin2027shellgame}
Shin, J., Hong, Y., Park, J., and Huang, X.
\newblock Can video world models track unobserved world states?
\newblock In \emph{ICLR}, 2027.

\bibitem[Skorokhodov et~al.(2022)Skorokhodov, Tulyakov, and
  Elhoseiny]{skorokhodov2022styleganv}
Skorokhodov, I., Tulyakov, S., and Elhoseiny, M.
\newblock {StyleGAN-V}: A continuous video generator with the price, image
  quality and perks of {StyleGAN2}.
\newblock In \emph{CVPR}, 2022.

\bibitem[Skoutnev et~al.(2027)Skoutnev, Acharya, Longhitano, Udell, Ellis, and
  Drori]{skoutnev2026twin}
Skoutnev, A., Acharya, K., Longhitano, G., Udell, M., Ellis, K., and Drori, I.
\newblock {Twin}: Playing an unknown game with a test-time digital twin.
\newblock In \emph{AAAI}, 2027.

\bibitem[Song et~al.(2025)Song, Chen, Simchowitz, Du, Tedrake, and
  Sitzmann]{song2025historyguided}
Song, K., Chen, B., Simchowitz, M., Du, Y., Tedrake, R., and Sitzmann, V.
\newblock History-guided video diffusion.
\newblock In \emph{ICML}, 2025.

\bibitem[Tang et~al.(2024{\natexlab{a}})Tang, Key, and
  Ellis]{tang2024worldcoder}
Tang, H., Key, D., and Ellis, K.
\newblock {WorldCoder}, a model-based {LLM} agent: Building world models by
  writing code and interacting with the environment.
\newblock In \emph{NeurIPS}, 2024{\natexlab{a}}.

\bibitem[Tang et~al.(2025)Tang, Ellis, Lohit, Jones, and
  Chatterjee]{tang2025proggen}
Tang, H., Ellis, K., Lohit, S., Jones, M.~J., and Chatterjee, M.
\newblock Programmatic video prediction using large language models.
\newblock In \emph{ICLR Workshop on World Models}, 2025.

\bibitem[Tang et~al.(2024{\natexlab{b}})Tang, Ranjan, Pangarkar, Liang, Wang,
  An, Rao, Jin, Wang, Cheng, Sun, Mu, Miller, Ma, Peng, Liu, and
  Xing]{tang2024txt360}
Tang, L., Ranjan, N., Pangarkar, O., Liang, X., Wang, Z., An, L., Rao, B., Jin,
  L., Wang, H., Cheng, Z., Sun, S., Mu, C., Miller, V., Ma, X., Peng, Y., Liu,
  Z., and Xing, E.~P.
\newblock {TxT360}: A top-quality {LLM} pre-training dataset requires the
  perfect blend.
\newblock In \emph{Hugging Face}, 2024{\natexlab{b}}.

\bibitem[{Team Wan} et~al.(2025){Team Wan}, Wang, Ai, Wen, Mao, Xie, Chen, Yu,
  Zhao, Yang, Zeng, Wang, Zhang, Zhou, Wang, Chen, Zhu, Zhao, Yan, Huang, Feng,
  Zhang, Li, Wu, Chu, Feng, Zhang, Sun, Fang, Wang, Gui, Weng, Shen, Lin, Wang,
  Wang, Zhou, Wang, Shen, Yu, Shi, Huang, Xu, Kou, Lv, Li, Liu, Wang, Zhang,
  Huang, Li, Wu, Liu, Pan, Zheng, Hong, Shi, Feng, Jiang, Han, Wu, and
  Liu]{wan2025wan}
{Team Wan}, Wang, A., Ai, B., Wen, B., Mao, C., Xie, C.-W., Chen, D., Yu, F.,
  Zhao, H., Yang, J., Zeng, J., Wang, J., Zhang, J., Zhou, J., Wang, J., Chen,
  J., Zhu, K., Zhao, K., Yan, K., Huang, L., Feng, M., Zhang, N., Li, P., Wu,
  P., Chu, R., Feng, R., Zhang, S., Sun, S., Fang, T., Wang, T., Gui, T., Weng,
  T., Shen, T., Lin, W., Wang, W., Wang, W., Zhou, W., Wang, W., Shen, W., Yu,
  W., Shi, X., Huang, X., Xu, X., Kou, Y., Lv, Y., Li, Y., Liu, Y., Wang, Y.,
  Zhang, Y., Huang, Y., Li, Y., Wu, Y., Liu, Y., Pan, Y., Zheng, Y., Hong, Y.,
  Shi, Y., Feng, Y., Jiang, Z., Han, Z., Wu, Z.-F., and Liu, Z.
\newblock {Wan}: Open and advanced large-scale video generative models.
\newblock In \emph{arXiv:2503.20314}, 2025.

\bibitem[Tong et~al.(2026)Tong, Fan, Nguyen, Brown, Zhou, Qian, Zheng,
  Vallaeys, Fergus, Murray, Ghazvininejad, Lewis, Ballas, Bar, Rabbat, Verbeek,
  Zettlemoyer, Sinha, LeCun, and Xie]{tong2026beyond}
Tong, S., Fan, D., Nguyen, J., Brown, E., Zhou, G., Qian, S., Zheng, B.,
  Vallaeys, T., Fergus, R., Murray, N., Ghazvininejad, M., Lewis, M., Ballas,
  N., Bar, A., Rabbat, M., Verbeek, J., Zettlemoyer, L., Sinha, K., LeCun, Y.,
  and Xie, S.
\newblock Beyond language modeling: An exploration of multimodal pretraining.
\newblock In \emph{ICML}, 2026.

\bibitem[Torne et~al.(2026)Torne, Pertsch, Walke, Vedder, Nair, Ichter, Ren,
  Wang, Tang, Stachowicz, Dhabalia, Equi, Vuong, Springenberg, Levine, Finn,
  and Driess]{torne2026mem}
Torne, M., Pertsch, K., Walke, H., Vedder, K., Nair, S., Ichter, B., Ren,
  A.~Z., Wang, H., Tang, J., Stachowicz, K., Dhabalia, K., Equi, M., Vuong, Q.,
  Springenberg, J.~T., Levine, S., Finn, C., and Driess, D.
\newblock {MEM}: Multi-scale embodied memory for vision language action models.
\newblock In \emph{CoRL}, 2026.

\bibitem[Unterthiner et~al.(2018)Unterthiner, van Steenkiste, Kurach, Marinier,
  Michalski, and Gelly]{unterthiner2018fvd}
Unterthiner, T., van Steenkiste, S., Kurach, K., Marinier, R., Michalski, M.,
  and Gelly, S.
\newblock Towards accurate generative models of video: A new metric \&
  challenges.
\newblock In \emph{arXiv:1812.01717}, 2018.

\bibitem[Valevski et~al.(2025)Valevski, Leviathan, Arar, and
  Fruchter]{valevski2025gamengen}
Valevski, D., Leviathan, Y., Arar, M., and Fruchter, S.
\newblock Diffusion models are real-time game engines.
\newblock In \emph{ICLR}, 2025.

\bibitem[Venturoli et~al.(2027)Venturoli, Savov, Wang, Pollefeys, and
  Van~Gool]{venturoli2027statecraft}
Venturoli, L., Savov, N., Wang, X., Pollefeys, M., and Van~Gool, L.
\newblock {StateCraft}: Augmenting video world models with abstract-state
  reasoning.
\newblock In \emph{ICLR}, 2027.

\bibitem[Wang et~al.(2026)Wang, Cui, Wang, Zhang, Wang, Zhang, Luo, Sun, Li,
  Wang, Yu, Zhao, Ao, Min, Men, Wu, Zhao, Zhang, Wang, Liu, He, Yang, Liu, Lin,
  Wang, and Huang]{wang2024emu3}
Wang, X., Cui, Y., Wang, J., Zhang, F., Wang, Y., Zhang, X., Luo, Z., Sun, Q.,
  Li, Z., Wang, Y., Yu, Q., Zhao, Y., Ao, Y., Min, X., Men, C., Wu, B., Zhao,
  B., Zhang, B., Wang, L., Liu, G., He, Z., Yang, X., Liu, J., Lin, Y., Wang,
  Z., and Huang, T.
\newblock Multimodal learning with next-token prediction for large multimodal
  models.
\newblock In \emph{Nature}, 2026.

\bibitem[Wang et~al.(2004)Wang, Bovik, Sheikh, and Simoncelli]{wang2004ssim}
Wang, Z., Bovik, A.~C., Sheikh, H.~R., and Simoncelli, E.~P.
\newblock Image quality assessment: From error visibility to structural
  similarity.
\newblock \emph{IEEE Transactions on Image Processing}, 13\penalty0
  (4):\penalty0 600--612, 2004.

\bibitem[Wei et~al.(2026)Wei, Liu, Ye, Wang, Wang, Wan, Gai, and
  Chen]{wei2026univideo}
Wei, C., Liu, Q., Ye, Z., Wang, Q., Wang, X., Wan, P., Gai, K., and Chen, W.
\newblock {UniVideo}: Unified understanding, generation, and editing for
  videos.
\newblock In \emph{ICLR}, 2026.

\bibitem[{World Labs Team}(2026)]{worldlabs2026atlas}
{World Labs Team}.
\newblock {Atlas}: A world model for spatial intelligence.
\newblock In \emph{World Labs Blog}, 2026.

\bibitem[Wu et~al.(2025{\natexlab{a}})Wu, Li, Zhou, Lin, Gao, Yan, Yin, Bai,
  Xu, Chen, Chen, Tang, Zhang, Wang, Yang, Yu, Cheng, Liu, Li, Zhang, Meng,
  Wei, Ni, Chen, Cao, Peng, Qu, Wu, Wang, Yu, Wen, Feng, Xu, Wang, Zhang, Zhu,
  Wu, Cai, and Liu]{wu2025qwenimage}
Wu, C., Li, J., Zhou, J., Lin, J., Gao, K., Yan, K., Yin, S.-m., Bai, S., Xu,
  X., Chen, Y., Chen, Y., Tang, Z., Zhang, Z., Wang, Z., Yang, A., Yu, B.,
  Cheng, C., Liu, D., Li, D., Zhang, H., Meng, H., Wei, H., Ni, J., Chen, K.,
  Cao, K., Peng, L., Qu, L., Wu, M., Wang, P., Yu, S., Wen, T., Feng, W., Xu,
  X., Wang, Y., Zhang, Y., Zhu, Y., Wu, Y., Cai, Y., and Liu, Z.
\newblock {Qwen-Image} technical report.
\newblock In \emph{arXiv:2508.02324}, 2025{\natexlab{a}}.

\bibitem[Wu et~al.(2026{\natexlab{a}})Wu, Wang, Zheng, Yan, Xiao, Luo, Wang,
  Li, Jiang, Liu, Zhou, Xia, Liu, Li, Deng, Luo, Zhang, Zhang, Liu, Lian, Wang,
  Wang, Huang, and Liu]{wu2025omnigen2}
Wu, C., Wang, J., Zheng, P., Yan, R., Xiao, S., Luo, X., Wang, Y., Li, W.,
  Jiang, X., Liu, Y., Zhou, J., Xia, Z., Liu, Z., Li, C., Deng, H., Luo, K.,
  Zhang, B., Zhang, J., Liu, D., Lian, D., Wang, X., Wang, Z., Huang, T., and
  Liu, Z.
\newblock {OmniGen2}: Towards instruction-aligned multimodal generation.
\newblock In \emph{CVPR}, 2026{\natexlab{a}}.

\bibitem[Wu et~al.(2026{\natexlab{b}})Wu, Zhang, Li, Zhao, Tian, Pang,
  Mehrotra, Wen, and Yang]{wu2026fastcwm}
Wu, H., Zhang, F., Li, Y., Zhao, Y., Tian, Y., Pang, L., Mehrotra, P., Wen, Q.,
  and Yang, M.-H.
\newblock {FastCWM}: Streaming code world models that learn from their own
  renders.
\newblock In \emph{arXiv:2612.01144}, 2026{\natexlab{b}}.

\bibitem[Wu et~al.(2024)Wu, Yin, Feng, He, Li, Hao, and Long]{wu2024ivideogpt}
Wu, J., Yin, S., Feng, N., He, X., Li, D., Hao, J., and Long, M.
\newblock {iVideoGPT}: Interactive {VideoGPTs} are scalable world models.
\newblock In \emph{NeurIPS}, 2024.

\bibitem[Wu et~al.(2025{\natexlab{b}})Wu, Yang, Po, Xu, Liu, Lin, and
  Wetzstein]{wu2025spatialmemory}
Wu, T., Yang, S., Po, R., Xu, Y., Liu, Z., Lin, D., and Wetzstein, G.
\newblock Video world models with long-term spatial memory.
\newblock In \emph{NeurIPS}, 2025{\natexlab{b}}.

\bibitem[Xiang et~al.(2024)Xiang, Liu, Gu, Gao, Ning, Zha, Feng, Tao, Hao, Shi,
  Liu, Xing, and Hu]{xiang2024pandora}
Xiang, J., Liu, G., Gu, Y., Gao, Q., Ning, Y., Zha, Y., Feng, Z., Tao, T., Hao,
  S., Shi, Y., Liu, Z., Xing, E.~P., and Hu, Z.
\newblock {Pandora}: Towards general world model with natural language actions
  and video states.
\newblock In \emph{arXiv:2406.09455}, 2024.

\bibitem[Xiao et~al.(2025)Xiao, Lan, Zhou, Ouyang, Yang, Zeng, and
  Pan]{xiao2025worldmem}
Xiao, Z., Lan, Y., Zhou, Y., Ouyang, W., Yang, S., Zeng, Y., and Pan, X.
\newblock {WorldMem}: Long-term consistent world simulation with memory.
\newblock In \emph{NeurIPS}, 2025.

\bibitem[Xie et~al.(2025{\natexlab{a}})Xie, Chen, Chen, Cai, Tang, Lin, Zhang,
  Li, Zhu, Lu, and Han]{xie2024sana}
Xie, E., Chen, J., Chen, J., Cai, H., Tang, H., Lin, Y., Zhang, Z., Li, M.,
  Zhu, L., Lu, Y., and Han, S.
\newblock {SANA}: Efficient high-resolution text-to-image synthesis with linear
  diffusion transformers.
\newblock In \emph{ICLR}, 2025{\natexlab{a}}.

\bibitem[Xie et~al.(2025{\natexlab{b}})Xie, Mao, Bai, Zhang, Wang, Lin, Gu,
  Chen, Yang, and Shou]{xie2024showo}
Xie, J., Mao, W., Bai, Z., Zhang, D.~J., Wang, W., Lin, K.~Q., Gu, Y., Chen,
  Z., Yang, Z., and Shou, M.~Z.
\newblock {Show-o}: One single transformer to unify multimodal understanding
  and generation.
\newblock In \emph{ICLR}, 2025{\natexlab{b}}.

\bibitem[Xie et~al.(2025{\natexlab{c}})Xie, Yang, and Shou]{xie2025showo2}
Xie, J., Yang, Z., and Shou, M.~Z.
\newblock {Show-o2}: Improved native unified multimodal models.
\newblock In \emph{NeurIPS}, 2025{\natexlab{c}}.

\bibitem[Xing et~al.(2026)Xing, Jiang, Tuo, Mao, Gai, Chen, Zhang, Pan, Han,
  Xiao, Yan, Xie, Zhong, Zhu, Shen, Huang, Liu, and Yang]{xing2026wanweaver}
Xing, J., Jiang, Z., Tuo, Y., Mao, C., Gai, X., Chen, X., Zhang, J., Pan, Y.,
  Han, Z., Xiao, J., Yan, K., Xie, C., Zhong, C., Zhu, K., Shen, T., Huang, L.,
  Liu, Y., and Yang, Y.
\newblock {Wan-Weaver}: Interleaved multi-modal generation via decoupled
  training.
\newblock In \emph{CVPR}, 2026.

\bibitem[Xing et~al.(2025)Xing, Dai, Weng, Wu, and Jiang]{aid2024}
Xing, Z., Dai, Q., Weng, Z., Wu, Z., and Jiang, Y.-G.
\newblock {AID}: Adapting {Image2Video} diffusion models for instruction-guided
  video prediction.
\newblock In \emph{ICCV}, 2025.

\bibitem[Xiong et~al.(2026)Xiong, Song, Kang, Yan, Jiang, Yang, Fu, Fotiadis,
  Liu, Liu, Yang, Lu, and Jacobs]{xiong2026actworld}
Xiong, Z., Song, Y., Kang, H., Yan, Q., Jiang, L., Yang, J., Fu, Z., Fotiadis,
  S., Liu, Z., Liu, B., Yang, Y., Lu, X., and Jacobs, N.
\newblock {ActWorld}: From explorable to interactive world model via
  action-aware memory.
\newblock In \emph{NeurIPS}, 2026.

\bibitem[Xu et~al.(2026{\natexlab{a}})Xu, Xie, Meng, Peng, Herau, Jiang, Hu,
  and Zhan]{xu2026remind}
Xu, T., Xie, Y., Meng, D., Peng, C., Herau, Q., Jiang, B., Hu, Y., and Zhan, W.
\newblock Teaching video generators to remember: Eliciting dynamic memory for
  out-of-sight state evolution.
\newblock In \emph{NeurIPS}, 2026{\natexlab{a}}.

\bibitem[Xu et~al.(2026{\natexlab{b}})Xu, Qin, Jin, Lai, Cao, Huang, and
  Zhang]{xu2026temporal}
Xu, Z., Qin, T., Jin, B., Lai, Z., Cao, M., Huang, L., and Zhang, P.
\newblock Incentivizing temporal-awareness in egocentric video understanding
  models.
\newblock In \emph{arXiv:2603.27184}, 2026{\natexlab{b}}.

\bibitem[Xue et~al.(2025)Xue, Yin, Yang, and Gao]{xue2025phyt2v}
Xue, Q., Yin, X., Yang, B., and Gao, W.
\newblock {PhyT2V}: {LLM}-guided iterative self-refinement for physics-grounded
  text-to-video generation.
\newblock In \emph{CVPR}, 2025.

\bibitem[Yang et~al.(2025{\natexlab{a}})Yang, Li, Yang, Zhang, Hui, Zheng, Yu,
  Gao, Huang, Lv, Zheng, Liu, Zhou, Huang, Hu, Ge, Wei, Lin, Tang, Yang, Tu,
  Zhang, Yang, Yang, Zhou, Zhou, Lin, Dang, Bao, Yang, Yu, Deng, Li, Xue, Li,
  Zhang, Wang, Zhu, Men, Gao, Liu, Luo, Li, Tang, Yin, Ren, Wang, Zhang, Ren,
  Fan, Su, Zhang, Zhang, Wan, Liu, Wang, Cui, Zhang, Zhou, and
  Qiu]{yang2025qwen3}
Yang, A., Li, A., Yang, B., Zhang, B., Hui, B., Zheng, B., Yu, B., Gao, C.,
  Huang, C., Lv, C., Zheng, C., Liu, D., Zhou, F., Huang, F., Hu, F., Ge, H.,
  Wei, H., Lin, H., Tang, J., Yang, J., Tu, J., Zhang, J., Yang, J., Yang, J.,
  Zhou, J., Zhou, J., Lin, J., Dang, K., Bao, K., Yang, K., Yu, L., Deng, L.,
  Li, M., Xue, M., Li, M., Zhang, P., Wang, P., Zhu, Q., Men, R., Gao, R., Liu,
  S., Luo, S., Li, T., Tang, T., Yin, W., Ren, X., Wang, X., Zhang, X., Ren,
  X., Fan, Y., Su, Y., Zhang, Y., Zhang, Y., Wan, Y., Liu, Y., Wang, Z., Cui,
  Z., Zhang, Z., Zhou, Z., and Qiu, Z.
\newblock {Qwen3} technical report.
\newblock In \emph{arXiv:2505.09388}, 2025{\natexlab{a}}.

\bibitem[Yang et~al.(2026{\natexlab{a}})Yang, Lin, Zhao, Xiao, He, Zhao, Deng,
  Li, Ding, Guo, Wang, Zhu, Nie, Zhu, Lin, Li, Huang, Shi, and
  Fan]{yang2026context}
Yang, C., Lin, Z., Zhao, Y., Xiao, F., He, H., Zhao, Q., Deng, C., Li, K.,
  Ding, Z., Guo, Y., Wang, F., Zhu, F., Nie, X., Zhu, S., Lin, S., Li, H.,
  Huang, W., Shi, G., and Fan, H.
\newblock Context unrolling in {Omni} models.
\newblock In \emph{arXiv:2604.21921}, 2026{\natexlab{a}}.

\bibitem[Yang et~al.(2026{\natexlab{b}})Yang, Ding, Quan, and
  Yang]{yang2026evolvewm}
Yang, J., Ding, Y., Quan, R., and Yang, Y.
\newblock {EvolveWM}: Sustaining continuous world state evolution in world
  models.
\newblock In \emph{arXiv:2612.20739}, 2026{\natexlab{b}}.

\bibitem[Yang et~al.(2024)Yang, Du, Ghasemipour, Tompson, Kaelbling,
  Schuurmans, and Abbeel]{yang2023unisim}
Yang, S., Du, Y., Ghasemipour, K., Tompson, J., Kaelbling, L., Schuurmans, D.,
  and Abbeel, P.
\newblock Learning interactive real-world simulators.
\newblock In \emph{ICLR}, 2024.

\bibitem[Yang et~al.(2026{\natexlab{c}})Yang, Huang, Chu, Xiao, Zhao, Wang, Li,
  Xie, Chen, Lu, Han, and Chen]{yang2026longlive}
Yang, S., Huang, W., Chu, R., Xiao, Y., Zhao, Y., Wang, X., Li, M., Xie, E.,
  Chen, Y., Lu, Y., Han, S., and Chen, Y.
\newblock {LongLive}: Real-time interactive long video generation.
\newblock In \emph{ICLR}, 2026{\natexlab{c}}.

\bibitem[Yang et~al.(2025{\natexlab{b}})Yang, Li, Zhang, Yin, Bai, Ma, Wang,
  Cai, Wong, Lu, and Jia]{yang2025vlipp}
Yang, X., Li, B., Zhang, Y., Yin, Z., Bai, L., Ma, L., Wang, Z., Cai, J., Wong,
  T.-T., Lu, H., and Jia, X.
\newblock {VLIPP}: Towards physically plausible video generation with vision
  and language informed physical prior.
\newblock In \emph{ICCV}, 2025{\natexlab{b}}.

\bibitem[Yang et~al.(2026{\natexlab{d}})Yang, Li, Lee, Yin, Zhang, Song, Jia,
  Cai, Wong, Jing, and Yang]{yang2026oneira}
Yang, X., Li, B., Lee, L., Yin, Z., Zhang, S., Song, Z., Jia, X., Cai, J.,
  Wong, T.-T., Jing, B., and Yang, M.
\newblock {Oneira}: From open-ended generation to open-world interaction in
  video world models.
\newblock In \emph{arXiv:2610.01614}, 2026{\natexlab{d}}.

\bibitem[Yang et~al.(2026{\natexlab{e}})Yang, Liu, Kou, Chen, Hu, Zhou, Zhao,
  Wei, Xia, Li, Liu, and Deng]{yang2026wla}
Yang, Y., Liu, Z., Kou, S., Chen, Y., Hu, Y., Zhou, J., Zhao, B., Wei, Z., Xia,
  X., Li, X., Liu, P., and Deng, Z.
\newblock World-language-action model for unified world modeling, language
  reasoning, and action synthesis.
\newblock In \emph{CoRL}, 2026{\natexlab{e}}.

\bibitem[Yang et~al.(2025{\natexlab{c}})Yang, Teng, Zheng, Ding, Huang, Xu,
  Yang, Hong, Zhang, Feng, Yin, Zhang, Wang, Cheng, Xu, Gu, Dong, and
  Tang]{yang2025cogvideox}
Yang, Z., Teng, J., Zheng, W., Ding, M., Huang, S., Xu, J., Yang, Y., Hong, W.,
  Zhang, X., Feng, G., Yin, D., Zhang, Y., Wang, W., Cheng, Y., Xu, B., Gu, X.,
  Dong, Y., and Tang, J.
\newblock {CogVideoX}: Text-to-video diffusion models with an expert
  transformer.
\newblock In \emph{ICLR}, 2025{\natexlab{c}}.

\bibitem[Ye et~al.(2026)Ye, Ge, Zheng, Gao, Yu, Kurian, Indupuru, Tan, Zhu,
  Xiang, Malik, Lee, Liang, Ranawaka, Gu, Xu, Wang, Hu, Narayan, Bjorck, Wang,
  Kim, Niu, Zheng, Xie, Wu, Wang, Julian, Xu, Du, Chebotar, Reed, Kautz, Zhu,
  Fan, and Jang]{ye2026dreamzero}
Ye, S., Ge, Y., Zheng, K., Gao, S., Yu, S., Kurian, G., Indupuru, S., Tan,
  Y.~L., Zhu, C., Xiang, J., Malik, A., Lee, K., Liang, W., Ranawaka, N., Gu,
  J., Xu, Y., Wang, G., Hu, F., Narayan, A., Bjorck, J., Wang, J., Kim, G.,
  Niu, D., Zheng, R., Xie, Y., Wu, J., Wang, Q., Julian, R., Xu, D., Du, Y.,
  Chebotar, Y., Reed, S., Kautz, J., Zhu, Y., Fan, L., and Jang, J.
\newblock World action models are zero-shot policies.
\newblock In \emph{CoRL}, 2026.

\bibitem[Yin et~al.(2025)Yin, Zhang, Zhang, Freeman, Durand, Shechtman, and
  Huang]{yin2024causvid}
Yin, T., Zhang, Q., Zhang, R., Freeman, W.~T., Durand, F., Shechtman, E., and
  Huang, X.
\newblock From slow bidirectional to fast autoregressive video diffusion
  models.
\newblock In \emph{CVPR}, 2025.

\bibitem[Yu et~al.(2025)Yu, Bai, Qin, Liu, Wang, Wan, Zhang, and
  Liu]{yu2025contextasmemory}
Yu, J., Bai, J., Qin, Y., Liu, Q., Wang, X., Wan, P., Zhang, D., and Liu, X.
\newblock {Context as Memory}: Scene-consistent interactive long video
  generation with memory retrieval.
\newblock In \emph{SIGGRAPH Asia}, 2025.

\bibitem[Zhang et~al.(2026{\natexlab{a}})Zhang, Qian, Kong, Jiang, Wang, Chen,
  Li, Chen, Wu, Chen, Li, Huang, Zhang, Li, Yu, Chen, Cheng, and
  Zhou]{zhang2026matrixgame4}
Zhang, J., Qian, R., Kong, K., Jiang, B., Wang, P., Chen, S., Li, T., Chen, G.,
  Wu, J., Chen, C., Li, Y., Huang, K., Zhang, H., Li, Y., Yu, W., Chen, G.,
  Cheng, Y., and Zhou, Y.
\newblock {Matrix-Game 4.0}: Harnessing video models for real-time playable
  game worlds.
\newblock In \emph{arXiv:2610.27999}, 2026{\natexlab{a}}.

\bibitem[Zhang et~al.(2025{\natexlab{a}})Zhang, Cai, Li, Wetzstein, and
  Agrawala]{zhang2025framepack}
Zhang, L., Cai, S., Li, M., Wetzstein, G., and Agrawala, M.
\newblock Frame context packing and drift prevention in next-frame-prediction
  video diffusion models.
\newblock In \emph{NeurIPS}, 2025{\natexlab{a}}.

\bibitem[Zhang et~al.(2018)Zhang, Isola, Efros, Shechtman, and
  Wang]{zhang2018lpips}
Zhang, R., Isola, P., Efros, A.~A., Shechtman, E., and Wang, O.
\newblock The unreasonable effectiveness of deep features as a perceptual
  metric.
\newblock In \emph{CVPR}, 2018.

\bibitem[Zhang et~al.(2025{\natexlab{b}})Zhang, Yang, Zhang, Hu, Zhu, Lin, Mei,
  Jiang, Peng, and Yuan]{zhang2025waver}
Zhang, Y., Yang, H., Zhang, Y., Hu, Y., Zhu, F., Lin, C., Mei, X., Jiang, Y.,
  Peng, B., and Yuan, Z.
\newblock {Waver}: Wave your way to lifelike video generation.
\newblock In \emph{arXiv:2508.15761}, 2025{\natexlab{b}}.

\bibitem[Zhang et~al.(2026{\natexlab{b}})Zhang, Zhang, Qi, Zhang, Lin, Zhang,
  Mu, Yang, Zeng, and Jin]{zhang2026imagewam}
Zhang, Y., Zhang, W., Qi, Z., Zhang, H., Lin, H., Zhang, J., Mu, Y., Yang, X.,
  Zeng, W., and Jin, X.
\newblock {ImageWAM}: Do world action models really need video generation, or
  just image editing?
\newblock In \emph{CoRL}, 2026{\natexlab{b}}.

\bibitem[Zhao et~al.(2026)Zhao, Xiang, Yu, Hu, Liu, Chen, Liu, Wang, Geng, Shi,
  Li, Shan, and Shen]{zhao2026jitworld}
Zhao, C., Xiang, X., Yu, Z., Hu, W., Liu, K., Chen, H., Liu, M., Wang, W.,
  Geng, H., Shi, D., Li, L., Shan, Y., and Shen, C.
\newblock {Just-in-Time Worlds}: An agentic world model that grows where you
  go.
\newblock In \emph{arXiv:2612.22951}, 2026.

\bibitem[Zhao et~al.(2025)Zhao, Wang, Zhu, Chen, Huang, Bao, and
  Wang]{zhao2025drivedreamer2}
Zhao, G., Wang, X., Zhu, Z., Chen, X., Huang, G., Bao, X., and Wang, X.
\newblock {DriveDreamer-2}: {LLM}-enhanced world models for diverse driving
  video generation.
\newblock In \emph{AAAI}, 2025.

\bibitem[Zheng et~al.(2024)Zheng, Xia, Huang, Zuo, Zhou, and Lu]{zheng2024doe}
Zheng, W., Xia, Z., Huang, Y., Zuo, S., Zhou, J., and Lu, J.
\newblock {Doe-1}: Closed-loop autonomous driving with large world model.
\newblock In \emph{arXiv:2412.09627}, 2024.

\bibitem[Zheng et~al.(2026)Zheng, Zhong, Wang, Dai, Liu, Chu, L{\"u}, Torr, and
  Lin]{zheng2026code2world}
Zheng, Y., Zhong, L., Wang, Y., Dai, R., Liu, K., Chu, X., L{\"u}, L., Torr,
  P., and Lin, K.~Q.
\newblock {Code2World}: A {GUI} world model via renderable code generation.
\newblock In \emph{NeurIPS}, 2026.

\bibitem[Zhou et~al.(2025)Zhou, Yu, Babu, Tirumala, Yasunaga, Shamis, Kahn, Ma,
  Zettlemoyer, and Levy]{zhou2024transfusion}
Zhou, C., Yu, L., Babu, A., Tirumala, K., Yasunaga, M., Shamis, L., Kahn, J.,
  Ma, X., Zettlemoyer, L., and Levy, O.
\newblock {Transfusion}: Predict the next token and diffuse images with one
  multi-modal model.
\newblock In \emph{ICLR}, 2025.

\bibitem[Zhou et~al.(2026)Zhou, Zhang, and Tai]{zhou2026statestream}
Zhou, J., Zhang, Y., and Tai, Y.-W.
\newblock {StateStream}: Agentic world-state reasoning and control for
  interactive long video generation.
\newblock In \emph{arXiv:2611.40451}, 2026.

\bibitem[Zhou et~al.(2027)Zhou, Gao, Wang, Wang, Wang, Yuan, Li, Ouyang, Shen,
  Lu, Xiao, Zhuang, and Shen]{zhou2027worldmembench}
Zhou, N., Gao, J., Wang, Q., Wang, W., Wang, J., Yuan, Y., Li, S., Ouyang, H.,
  Shen, Y., Lu, W., Xiao, J., Zhuang, Y., and Shen, Y.
\newblock {WorldMemBench}: A comprehensive benchmark for memory of video world
  models.
\newblock In \emph{ICLR}, 2027.

\bibitem[Zhu et~al.(2027)Zhu, Sun, Jiang, Wang, Ni, Xu, Liu, and
  Xu]{zhu2027longforcing}
Zhu, Z., Sun, Z., Jiang, F., Wang, M., Ni, J., Xu, T.-B., Liu, Z., and Xu, M.
\newblock {LongForcing}: Scaling temporal manifold matching for long-horizon
  world rollout.
\newblock In \emph{ICLR}, 2027.

\bibitem[Zhuang et~al.(2024)Zhuang, Li, Chen, Wang, Liu, Qiao, and
  Wang]{zhuang2024vlogger}
Zhuang, S., Li, K., Chen, X., Wang, Y., Liu, Z., Qiao, Y., and Wang, Y.
\newblock {Vlogger}: Make your dream a vlog.
\newblock In \emph{CVPR}, 2024.

\bibitem[Zou et~al.(2026)Zou, Huang, Dong, Tian, Zheng, Liu, He, Liu, Qiao, and
  Liu]{zou2025unimmmu}
Zou, K., Huang, Z., Dong, Y., Tian, S., Zheng, D., Liu, H., He, J., Liu, B.,
  Qiao, Y., and Liu, Z.
\newblock {Uni-MMMU}: A massive multi-discipline multimodal unified benchmark.
\newblock In \emph{ACL}, 2026.

\end{thebibliography}
\bibliographystyle{icml2027}

\appendix
\begin{figure*}[t]
\centering
\footnotesize
\begin{minipage}[t]{0.48\linewidth}
\raggedright
{\scriptsize chunk 481, 96.2s}
\end{minipage}%
\hspace{0.04\linewidth}%
\begin{minipage}[t]{0.48\linewidth}
\raggedright
{\scriptsize chunk 482, 96.4s\quad action {\ttfamily yaw+24 pitch+3}}
\end{minipage}
\par\vspace{1.5pt}
\includegraphics[width=\linewidth]{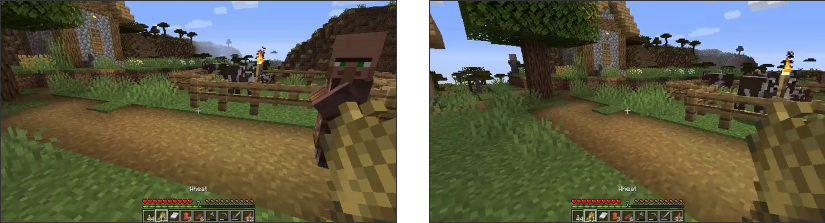}
\par\vspace{4pt}
\begin{tabular}{@{}p{0.14\linewidth}@{\hspace{0.03\linewidth}}p{0.83\linewidth}@{}}
\raggedright Tier 1\\{\scriptsize 44 tokens on average} &
\raggedright ``The target view shows a dirt path winding leftward, bordered by green grass and a wooden fence. A large tree with a thick brown trunk and dense green foliage stands left-center, partially obscuring a distant stone building.''
\tabularnewline[8pt]
\raggedright Tier 2\\{\scriptsize 100 tokens on average} &
\looseness=-1 ``The player turns left, revealing more of the tree and house to the left. A dirt path curves through grass, leading toward a stone and wood house with a wooden door. A large oak tree with green leaves stands left of center, its trunk near the path. In the distance, a hillside covered in grass and small trees rises under a clear blue sky with white clouds. A cow with black and white patches stands right of center, facing left. The player holds wheat in their hand at the lower right. The scene is brightly lit by daylight, and the weather is clear. No open screen is visible.''
\tabularnewline[8pt]
\raggedright Tier 3\\{\scriptsize\mbox{165--190 tokens on average}} &
\raggedright ``The view turns left, revealing a large oak tree and the stone house on the left. The villager moves out of view to the right, and the cows shift slightly within their fenced enclosure. A dirt path runs from the lower centre toward the middle of the scene, bordered by tall green grass on both sides. To the left, a large oak tree with a thick brown trunk and dense green leaves stands close to the path, its canopy extending into the upper left of the frame. Behind the tree, a cobblestone house with a wooden door and a small window is visible, partially obscured by foliage. To the right, a wooden fence encloses an area where several black-and-white cows are grazing; one cow stands near the fence, facing left, while others are clustered further back. The terrain is flat and grassy, with scattered trees and bushes in the distance under a bright blue sky with a few white clouds. The player holds wheat in their hand at the lower right, its golden stalks clearly visible. The scene is brightly lit by daylight, suggesting midday weather.''
\tabularnewline
\end{tabular}
\caption{\looseness=-1 \textbf{Three tiers of state detail.}  The ground-truth frames that close chunks 481 and 482 of a human-play test episode, with the player turning left (positive yaw), and the annotated dense state of each tier for chunk 482.  Each tier names more of the scene than the one above it.}
\label{fig:state_tiers}
\end{figure*}

\newpage

\section{Training and Inference Details}
\label{app:training_details}

\looseness=-1
For each video chunk, training draws an independent noise level $t_k\sim\mathcal{U}(0.001,0.999)$.  Each chunk spans 0.2s and occupies a fixed number of latent tokens.  The separate-encoder setup, an MMDiT-like architecture \citep{esser2024scaling}, reads the final-layer features ($n=L$) of the frozen language model of Qwen3-VL-2B-Instruct.  Training drops the scene state, together with any dense states, and the actions with probability 0.1 each, which makes classifier-free guidance \citep{ho2022classifierfree} available at sampling time.  On a single domain such as Minecraft, however, we find that the model needs no guidance, and we sample every reported rollout at guidance scale 1.  This matches Dreamer~4 \citep{hafner2025dreamer4} and Open Dreamer \citep{marti2026opendreamer}, whose Minecraft world models also sample without guidance.  Rollouts use 50 Euler denoising steps and history noise $\tau\in\{0,0.1\}$.

\begin{table*}[t]
\centering
\caption{\looseness=-1 \textbf{Language granularity of video models.}  Text tokens per frame and text updates per second (Sec.~\ref{sec:introduction}) for current video models and for our three tiers of dense states; $\sim$ marks estimates from published prompts over each model's default clip (Wan2.1 and Wan2.2: umT5 tokens, 81 frames at 16\,fps; Cosmos-Predict2.5: Qwen tokens, 93 at 16\,fps; Cosmos 3: Qwen3-VL tokens, 189 at 24\,fps; MiniMax H3: Qwen3-VL tokens, three model-card prompts over 5--10s at 24\,fps; Hy-Nomas: benchmark captions and turns, median 10s at 24\,fps; TV2TV: Llama tokens at 16\,fps, one sports caption every 1.9s on average).  Prompted models update their text once per clip or user turn, every five to ten seconds, and TV2TV describes sports video about every two seconds, while our dense states describe the scene five times per second.}
\label{tab:language_granularity}
\tablefont
\setlength{\tabcolsep}{3pt}
\begin{tabular}{@{}l cc@{}}
\toprule
Model & Text tokens per frame & Text updates per second \\
\midrule
Hy-Nomas \citep{chen2026hynomas} & $\sim$1.4--1.7 & $\sim$0.10 \\
Wan2.1 \citep{wan2025wan} & $\sim$1.6 & 0.20 \\
Wan2.2 \citep{wan2025wan} & $\sim$1.5 & 0.20 \\
Cosmos-Predict2.5 \citep{nvidia2025cosmospredict25} & $\sim$1.7 & 0.17 \\
Cosmos 3 \citep{nvidia2026cosmos3} & $\sim$8.2--9.8 & 0.13 \\
MiniMax H3 \citep{minimax2026h3} & $\sim$2.2--6.7 & $\sim$0.10--0.20 \\
TV2TV \citep{han2025tv2tv} & $\sim$1.3 & $\sim$0.53 \\
\midrule
\oursrow Ours, Tier~1 & 11 & 5 \\
\oursrow Ours, Tier~2 & 25 & 5 \\
\oursrow Ours, Tier~3 & 41--47 & 5 \\
\bottomrule
\end{tabular}
\end{table*}

\paragraph{Annotated Dense States.}
\label{app:state_annotations}
\looseness=-1
A vision--language model writes every annotated dense state offline from its two ground-truth frames (Sec.~\ref{sec:causal_narration}), and no dense state refers to anything outside that pair.  Annotations come in three tiers of increasing detail.  Qwen3-VL-8B-Instruct writes Tier~1, in which each dense state describes the visible scene in 25--50 words, about 44 tokens.  It also writes Tier~2, which pairs a 70--110-word description of the closing frame alone with one sentence on what changes between the two frames, about 100 tokens per chunk.  Qwen3.8-27B \citep{qwen2026qwen38} writes Tier~3, with one or two sentences on the change and a description of about 135 words, 165--190 tokens per chunk.  Fig.~\ref{fig:state_tiers} and Tab.~\ref{tab:language_granularity} compare the three tiers.

\subsection{Training Infrastructure and Dynamic Packing}
\label{app:infrastructure}

\looseness=-1
Our implementation pairs the Qwen3-VL-2B-Instruct text trunk \citep{bai2025qwen3vl} with a parallel visual expert operating on Wan video latents \citep{wan2025wan}.  We train on eight-GPU NVIDIA H200 nodes with FSDP2 sharding, BF16 computation, and activation checkpointing; the code also supports Ulysses context parallelism \citep{jacobs2024ulysses}.  CPU workers load WebDataset shards and assemble text, actions, dense states, and video under a fixed token budget, combining shorter documents through dynamic packing while excluding padding tokens from supervision.  FlexAttention keeps packed training windows separate and applies causal attention within each window and bidirectional attention inside each chunk.

\subsection{Evaluation Measures}
\label{app:evaluation}

\looseness=-1
Tabs.~\ref{tab:rollout_stability}--\ref{tab:revisit_memory} score the seven evaluated conditions on the same 266 test windows of 64 chunks, drawn by fixed rules from 72 bot-play and 117 human-play videos excluded from training.  Every rollout receives the ground-truth first chunk of its window, a single frame, and generates every later chunk from its own history at history noise $\tau=0.1$ (Tab.~\ref{tab:rollout_stability} adds clean history, $\tau=0$), with supplied actions and seeds identical across conditions.  All conditions except Frozen LM ($a_k$) also receive the window's scene state.  In the stability test, a chunk is out of range when its luminance, texture, palette, or frame-to-frame motion leaves the range its ground-truth video spans over the window, widened by fixed tolerances.  Failure begins at the first out-of-range chunk between 1.6 and 12s from which at least 70\% of the remaining chunks are out of range, and the valid horizon is the time before failure, 12.6s for a valid rollout.  Among rollouts with an out-of-range chunk during 6.4--12.6s, 53\% of those of Joint training (+~$s_k$) end valid at $\tau=0.1$ and 50\% at $\tau=0$, against 23--39\% for the other six models.  Claude Opus 5.5 serves as the blind vision--language judge in every judged test.  For the blind preference test of Tab.~\ref{tab:blind_preference}, the judge sees nine ground-truth frames spanning a window and, below them, the frames of four rollouts at the same chunks, shuffled and relabeled per window, and ranks the rollouts by stability, faithfulness to the ground-truth scene (including returns after a look-away), and motion, in two independent passes.  One ranking holds the three frozen-LM models and Joint training (+~$s_k$), and in three further rankings another model replaces it against the same frozen-LM rollouts.

\begin{table}[t]
\centering
\caption{\looseness=-1 \textbf{Blind preference.}  A blind vision--language judge ranks four rollouts of each window in Tab.~\ref{tab:rollout_stability}.  First is how often a model ranks first (chance 25\%), and mean rank runs from 1 (best) to~4.  Joint training (+~$s_0$) and both separate-encoder models each replace Joint training (+~$s_k$) in a further ranking against the same frozen-LM rollouts; the judge prefers our final model, Joint training (+~$s_k$), on Solaris and VPT.}
\label{tab:blind_preference}
\tablefont
\setlength{\tabcolsep}{5pt}
\begin{tabular}{@{}l cc cc@{}}
\toprule
& \multicolumn{2}{c}{Solaris ($n{=}135$)} & \multicolumn{2}{c}{VPT ($n{=}131$)} \\
\cmidrule(lr){2-3}\cmidrule(lr){4-5}
& First & Mean & First & Mean \\
Setup & (\%)\,$\uparrow$ & rank\,$\downarrow$ & (\%)\,$\uparrow$ & rank\,$\downarrow$ \\
\midrule
Separate encoder (+ $s_0$)        & 11 & 3.05 & 46 & 1.82 \\
Separate encoder (+ $s_k$)        & 18 & 2.70 & 58 & 1.63 \\
Frozen LM ($a_k$)     & 17 & 2.69 & 2 & 3.26 \\
Frozen LM (+ $s_0$)     & 17 & 2.84 & 2 & 3.29 \\
Frozen LM (+ $s_k$)& 21 & 2.53 & 21 & 2.12 \\
Joint training (+ $s_0$)  & 28 & 2.43 & 56 & 1.69 \\
\oursrow Joint training (+ $s_k$)     & \textbf{46} & \textbf{1.94} & \textbf{74} & \textbf{1.32} \\
\bottomrule
\end{tabular}
\end{table}

\begin{table*}[t]
\centering
\caption{\looseness=-1 \textbf{Conventional video metrics at both history-noise levels.}  FVD over the Solaris ($n{=}135$) and VPT ($n{=}131$) windows and over all windows in three time bins, FID per source, and LPIPS, PSNR, and SSIM against ground truth over the first second and at the 64 look-away returns.  Our final model, Joint training (+~$s_k$), scores best in every column at both levels.}
\label{tab:conventional_full}
\tablefont
\setlength{\tabcolsep}{3.2pt}
\begin{tabular}{@{}l ccccc cc ccc ccc@{}}
\toprule
& \multicolumn{5}{c}{FVD\,$\downarrow$} & \multicolumn{2}{c}{FID\,$\downarrow$} & \multicolumn{3}{c}{First second} & \multicolumn{3}{c}{Look-away return} \\
\cmidrule(lr){2-6}\cmidrule(lr){7-8}\cmidrule(lr){9-11}\cmidrule(lr){12-14}
Setup & Solaris & VPT & 0--4s & 4--8s & 8--12s & Solaris & VPT & LPIPS\,$\downarrow$ & PSNR\,$\uparrow$ & SSIM\,$\uparrow$ & LPIPS\,$\downarrow$ & PSNR\,$\uparrow$ & SSIM\,$\uparrow$ \\
\midrule
\multicolumn{14}{@{}l}{History noise $\tau=0.1$} \\
Separate encoder (+ $s_0$)   & 72 & 172 & 77 & 135 & 157 & 25.6 & 33.7 & 0.197 & 26.17 & 0.722 & 0.460 & 18.06 & 0.497 \\
Separate encoder (+ $s_k$)   & 56 & 161 & 60 & 131 & 148 & 21.0 & 28.5 & 0.187 & 26.51 & 0.727 & 0.451 & 18.32 & 0.503 \\
Frozen LM ($a_k$)            & 61 & 297 & 79 & 183 & 272 & 20.3 & 51.4 & 0.188 & 26.98 & 0.738 & 0.456 & 18.65 & 0.539 \\
Frozen LM (+ $s_0$)          & 63 & 289 & 86 & 192 & 223 & 20.8 & 57.0 & 0.197 & 26.61 & 0.733 & 0.469 & 18.71 & 0.528 \\
Frozen LM (+ $s_k$)          & 52 & 171 & 65 & 125 & 146 & 18.3 & 31.9 & 0.192 & 26.58 & 0.735 & 0.456 & 18.51 & 0.518 \\
Joint training (+ $s_0$)     & 54 & 153 & 63 & 119 & 135 & 20.2 & 28.4 & 0.185 & 26.40 & 0.727 & 0.427 & 18.80 & 0.502 \\
\oursrow Joint training (+ $s_k$)     & \textbf{42} & \textbf{117} & \textbf{46} & \textbf{100} & \textbf{108} & \textbf{15.3} & \textbf{21.7} & \textbf{0.173} & \textbf{27.36} & \textbf{0.746} & \textbf{0.412} & \textbf{19.36} & \textbf{0.564} \\
\midrule
\multicolumn{14}{@{}l}{Clean history, $\tau=0$} \\
Separate encoder (+ $s_0$)   & 71 & 160 & 73 & 130 & 145 & 26.5 & 33.5 & 0.197 & 26.12 & 0.720 & 0.464 & 17.85 & 0.478 \\
Separate encoder (+ $s_k$)   & 56 & 146 & 59 & 123 & 129 & 21.9 & 27.8 & 0.187 & 26.45 & 0.726 & 0.442 & 18.36 & 0.523 \\
Frozen LM ($a_k$)            & 83 & 224 & 70 & 161 & 211 & 24.8 & 47.9 & 0.188 & 26.96 & 0.737 & 0.490 & 17.63 & 0.513 \\
Frozen LM (+ $s_0$)          & 81 & 288 & 83 & 182 & 220 & 23.7 & 59.5 & 0.198 & 26.65 & 0.735 & 0.501 & 17.53 & 0.504 \\
Frozen LM (+ $s_k$)          & 64 & 234 & 68 & 152 & 189 & 24.7 & 37.6 & 0.192 & 26.58 & 0.736 & 0.468 & 18.07 & 0.509 \\
Joint training (+ $s_0$)     & 54 & 141 & 60 & 121 & 122 & 21.0 & 28.3 & 0.185 & 26.37 & 0.726 & 0.431 & 18.75 & 0.514 \\
\oursrow Joint training (+ $s_k$)     & \textbf{41} & \textbf{117} & \textbf{46} & \textbf{100} & \textbf{105} & \textbf{16.5} & \textbf{21.3} & \textbf{0.173} & \textbf{27.35} & \textbf{0.746} & \textbf{0.415} & \textbf{19.37} & \textbf{0.571} \\
\bottomrule
\end{tabular}
\end{table*}

\looseness=-1
Look-aways are detected from the supplied camera actions: the view departs until it shares at most 20\% of its field with the view before departure (the anchor view) and returns to at least 85\% overlap, and the absence runs from the last anchor view to the return.  The semantic revisit test of Tab.~\ref{tab:revisit_memory} averages two independent passes over the 45 detected events on which the ground-truth video succeeds in~both~passes.

\looseness=-1
The conventional metrics of Tabs.~\ref{tab:conventional_metrics} and~\ref{tab:conventional_full} compare each condition's rollouts with the ground-truth videos of the same windows.  FVD \citep{unterthiner2018fvd} uses the I3D features of the StyleGAN-V implementation \citep{skorokhodov2022styleganv} on 15 non-overlapping 16-frame clips per window, covering 0.05--12s, after resizing each frame to 224 pixels on its shorter side and cropping the center, and FID \citep{heusel2017fid} uses the Inception-v3 pool features of the frame that closes each chunk.  LPIPS \citep{zhang2018lpips} with AlexNet features, PSNR, and SSIM \citep{wang2004ssim} compare each generated frame with the ground-truth frame at the same time.  We average the scores over the first second and also report them at the frame that closes the return chunk of the 64 detected look-away events whose ground-truth return resembles the view before departure more than the views while away do, by a fixed margin.

\begin{table}[t]
\centering
\caption{\looseness=-1 \textbf{Rollout stability across tiers of state detail.}  Joint training (+~$s_k$) fine-tuned on the dense states of each tier, scored as in Tab.~\ref{tab:rollout_stability}.  At $\tau=0.1$, Tier~2 is the most stable on every measure.}
\label{tab:tier_stability}
\tablefont
\setlength{\tabcolsep}{2.3pt}
\begin{tabular}{@{}l ccc ccc@{}}
\toprule
& \multicolumn{3}{c}{Solaris ($n{=}135$)} & \multicolumn{3}{c}{VPT ($n{=}131$)} \\
\cmidrule(lr){2-4}\cmidrule(lr){5-7}
& Valid & Horizon & Mess & Valid & Horizon & Mess \\
Dense states & (\%)\,$\uparrow$ & (s)\,$\uparrow$ & (\%)\,$\downarrow$ & (\%)\,$\uparrow$ & (s)\,$\uparrow$ & (\%)\,$\downarrow$ \\
\midrule
\multicolumn{7}{@{}l}{Clean history, $\tau=0$} \\
Tier 1 & 87 & 11.9 & 10.5 & \textbf{64} & \textbf{10.6} & \textbf{27.6} \\
Tier 2 & 87 & 12.1 & 8.5 & 61 & 10.1 & 31.7 \\
Tier 3 & \textbf{90} & \textbf{12.2} & \textbf{7.2} & 59 & 10.3 & 33.2 \\
\midrule
\multicolumn{7}{@{}l}{History noise $\tau=0.1$} \\
Tier 1 & 89 & 12.0 & 9.8 & 66 & 10.6 & 27.4 \\
Tier 2 & \textbf{91} & \textbf{12.2} & \textbf{6.8} & \textbf{71} & \textbf{11.2} & \textbf{23.9} \\
Tier 3 & 88 & 12.0 & 9.3 & 65 & 10.8 & 25.4 \\
\bottomrule
\end{tabular}
\end{table}

\begin{table}[t]
\centering
\caption{\looseness=-1 \textbf{Memory across tiers of state detail.}  The models of Tab.~\ref{tab:tier_stability} on the semantic revisit test of Tab.~\ref{tab:revisit_memory} and the block-change test of Tab.~\ref{tab:block_pairs}, scored the same way.  Tier~1 returns to the same place most often, and Tier~2 makes and keeps the most block changes.}
\label{tab:tier_memory}
\tablefont
\setlength{\tabcolsep}{2.3pt}
\begin{tabular}{@{}l ccc ccc@{}}
\toprule
& \multicolumn{3}{c}{Revisit success (\%) $\uparrow$} & \multicolumn{3}{c}{Block change (\%) $\uparrow$} \\
\cmidrule(lr){2-4}\cmidrule(lr){5-7}
Dense states & \makebox[19.8pt]{All} & \makebox[19.8pt]{Short} & \makebox[19.8pt]{Long} & Made & Kept & Kept\,$|$\,made \\
\midrule
Tier 1 & \textbf{72} & \textbf{78} & \textbf{66} & 76 & 68 & 90 \\
Tier 2 & 64 & 76 & 52 & \textbf{87} & \textbf{82} & \textbf{94} \\
Tier 3 & 63 & 74 & 52 & 78 & 70 & 89 \\
\bottomrule
\end{tabular}
\end{table}

\looseness=-1
The block-change test of Tab.~\ref{tab:block_pairs}, at $\tau=0.1$, draws one window from each of 60 further human-play test episodes, 30 breaks and 30 placements, with at most three windows per player.  A window opens one chunk before a run of attack or use actions whose break or placement the game's own event log confirms within the run or the chunk after, with no menu open and the view within 60$^\circ$ of level.  After the run, which the idle twin replaces with idle chunks, both twins follow the same script to the window's end: three idle chunks, six turns of 30$^\circ$, ten idle chunks, six turns back, and idle chunks.  Each judged image shows one rollout at the start, three chunks after the run, midway through the time away, and when the turn back ends, with the crosshair region enlarged and dark windows brightened for display.  The judge answers in two independent passes with new random file names, and no batch holds two images of one window.  A window is valid when its ground-truth video, shown at the start and where the change lands, shows the change in both passes, as 41 of the 60 windows do.  Kept requires a made change that also holds on return, with both twins showing a different view midway through the time away, and Kept\,$|$\,made divides Kept by Made.  Same and Coherent require both twins to return to the same place and to stay coherent, respectively.  Unclear answers count as failures, and a window's score averages the two passes.

\begin{figure*}[t]
\centering
\includegraphics[width=\linewidth]{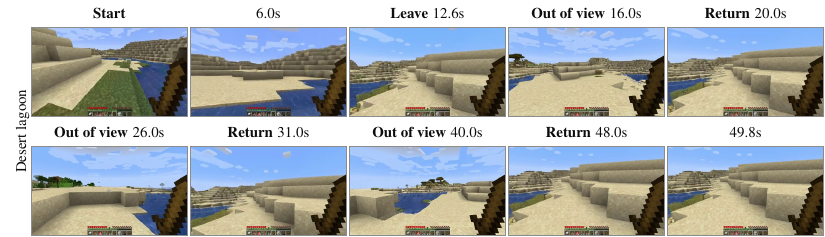}
\caption{\looseness=-1 \textbf{Longer rollout of 50s.}  A rollout of 250 chunks by Joint training (+~$s_k$) after fine-tuning on windows of up to 50s, from one ground-truth frame.  The player's actions drive the first 12s, and the view then turns away and back three times.  Every Return frame shows the same scene as the Leave frame, and the frames stay sharp to the end.}
\label{fig:supp_long_rollouts}
\end{figure*}

\section{Tiers of State Detail}
\label{app:state_detail}

\looseness=-1
Our model, Joint training (+~$s_k$), first trains on Tier~1 and then trains further on the annotated dense states of each of the three tiers, giving one model per tier that writes dense states of its tier during rollout (at most 128, 256, and 512 tokens for Tiers~1 to~3).  We score the three models on the 266 test windows at both history-noise levels.  At \mbox{$\tau=0.1$}, Tier~2 is the most stable on every measure (Tab.~\ref{tab:tier_stability}); at \mbox{$\tau=0$}, Tier~3, whose predicted dense states average 168 tokens, is the most stable on bot play and Tier~1 on human play.  On the memory tests of Sec.~\ref{sec:memory_evaluation} (Tab.~\ref{tab:tier_memory}), Tier~1 returns to the same place most often after a look-away, and Tier~2 makes and keeps the most block changes; every tier keeps at least 89\% of the changes it makes.  At \mbox{$\tau=0.1$}, the longer Tier~3 text brings no further gain in stability or memory, likely because Tier~2 already describes most of what these Minecraft scenes contain, and we therefore favor Tier~2 among the three tiers.

\enlargethispage{-268pt}%
\section{Longer Rollouts}
\label{app:long_rollouts}

\looseness=-1
We initialize from Joint training (+~$s_k$) and fine-tune it further on windows of up to 250 chunks (50s).  Fig.~\ref{fig:supp_long_rollouts} shows a rollout of 250 chunks at $\tau=0.1$ after this fine-tuning, from one ground-truth frame.

\makeatletter
\setlength{\@fptop}{0pt}%
\setlength{\@fpbot}{0pt plus 1fil}%
\setlength{\@dblfptop}{0pt}%
\setlength{\@dblfpbot}{0pt plus 1fil}%
\makeatother
\section{Extended Discussion}
\label{app:extended_discussion}

\looseness=-1
A dense state says which objects are present and where they are after the last action, and leaves the rest to the generator.  At a high noise level $t_k$, the noised chunk carries little information about the scene, so we expect the dense state to matter most in the early denoising steps; eDiff-I likewise finds that text shapes coarse structure at high noise while visual features take over later \citep{balaji2022ediffi}.  Training the language model should help from both sides: the flow loss teaches it which parts of the history the generator uses, and the CE term teaches it to describe what changed.

\onecolumn
\section{Additional Qualitative Results}
\label{app:more_qualitative}

\begin{figure*}[!ht]
\centering
\includegraphics[width=\linewidth]{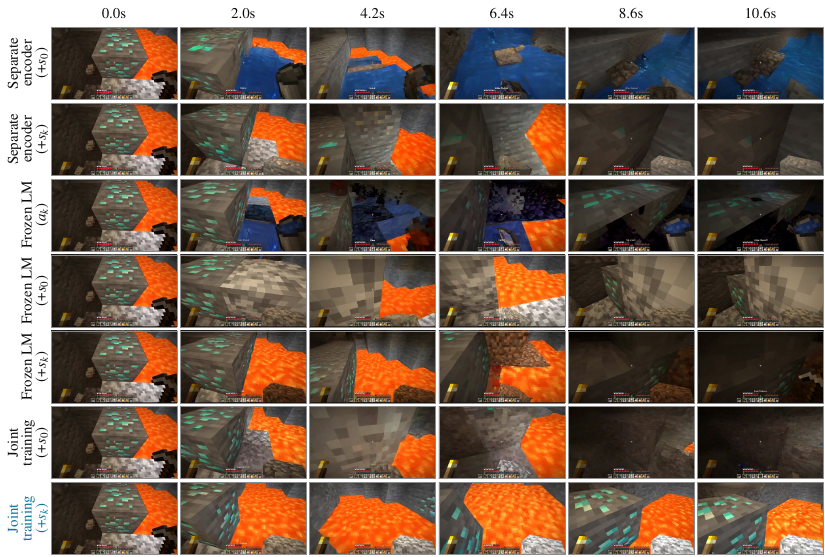}
\caption{\looseness=-1 \textbf{Rollout stability: diamond ore beside a lava pool.}  A human-play window in which the player moves along a lava pool next to diamond ore and turns, every row starting from the same frame.  Our final model, Joint training (+~$s_k$), keeps the ore and the lava, while the other rows lose the lava, turn it into water, or darken the cave.  Frames brightened for display.}
\label{fig:supp_qual_diamond_lava}
\end{figure*}

\begin{figure*}[!ht]
\centering
\includegraphics[width=\linewidth]{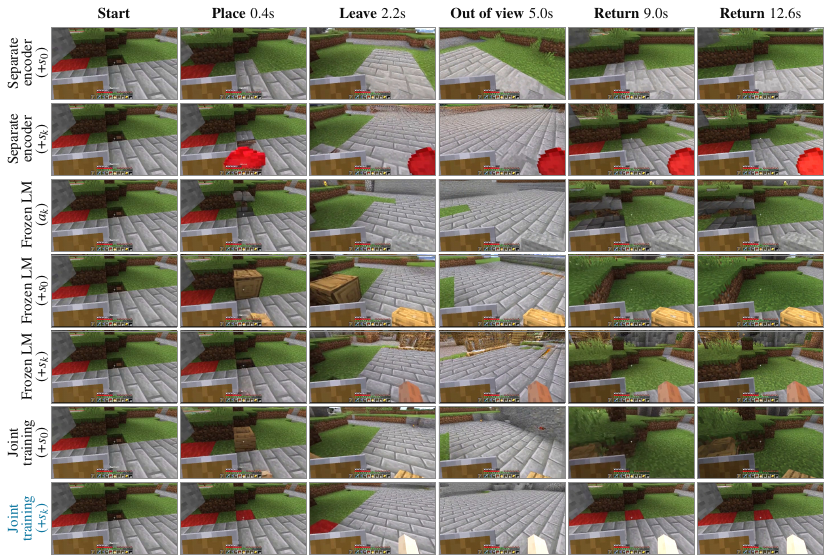}
\caption{\looseness=-1 \textbf{Memory: a block placed beside a path.}  The player places a red wool block in a hole beside a stone-brick path (Place), turns away, and turns back.  Our final model, Joint training (+~$s_k$), shows the red block in its place in both Return columns, while the other rows place another block or none and show no red block there on return.  Frames brightened for display.}
\label{fig:supp_qual_red_wool}
\end{figure*}

\begin{figure*}[!ht]
\centering
\includegraphics[width=\linewidth]{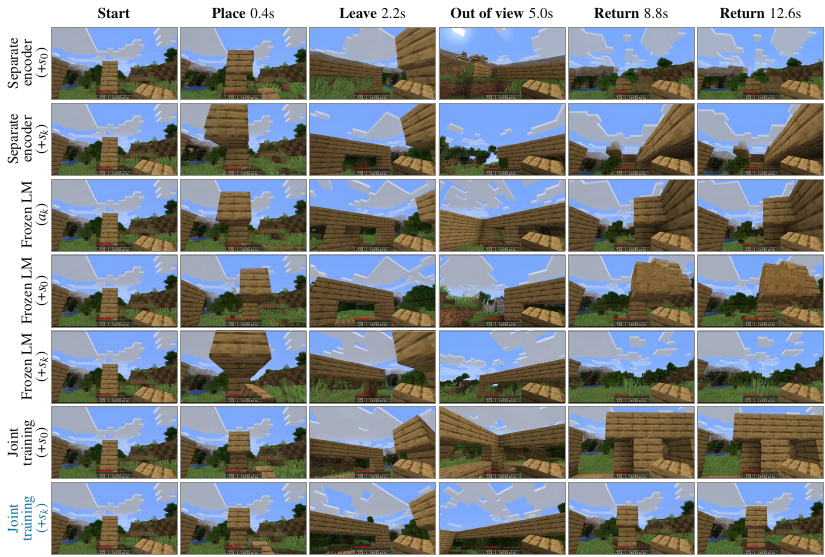}
\caption{\looseness=-1 \textbf{Memory: a taller pillar.}  The player adds a block to the top of a plank pillar (Place), turns away, and turns back.  Our final model, Joint training (+~$s_k$), shows the taller pillar in both Return columns, while the other rows come back to a stub, a wall, an arch, a swollen block, or no pillar at all.}
\label{fig:supp_qual_pillar_planks}
\end{figure*}

\begin{figure*}[!ht]
\centering
\includegraphics[width=\linewidth]{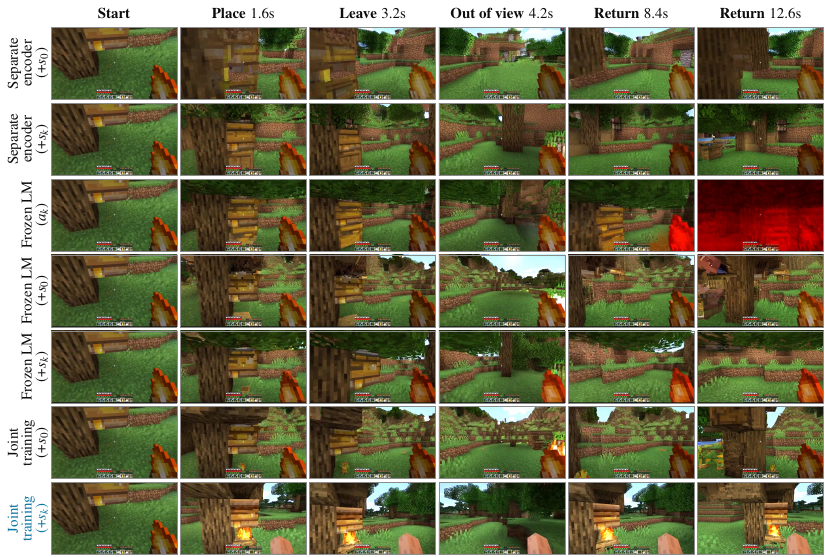}
\caption{\looseness=-1 \textbf{Memory: a campfire under a beehive.}  The player places a campfire under a beehive (Place), turns away, and turns back.  Our final model, Joint training (+~$s_k$), shows the campfire still burning under the beehive in both Return columns, while the other rows keep the campfire in hand and come back to a changed tree, another place, or a red screen.  Frames brightened for display.}
\label{fig:supp_qual_campfire}
\end{figure*}

\begin{figure*}[!ht]
\centering
\includegraphics[width=\linewidth]{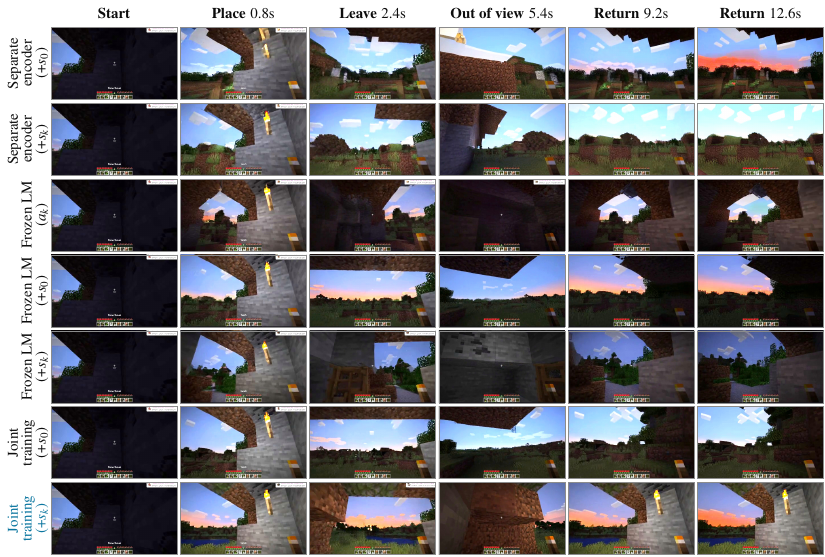}
\caption{\looseness=-1 \textbf{Memory: a torch under a cliff at dusk.}  The player places a torch on a stone wall under a dirt overhang (Place), turns away, and turns back.  Our final model, Joint training (+~$s_k$), shows the torch at the same spot in both Return columns, while the other rows come back to a wall with no torch or to open land.  Frames brightened for display.}
\label{fig:supp_qual_dusk_torch}
\end{figure*}

\begin{figure*}[!ht]
\centering
\includegraphics[width=\linewidth]{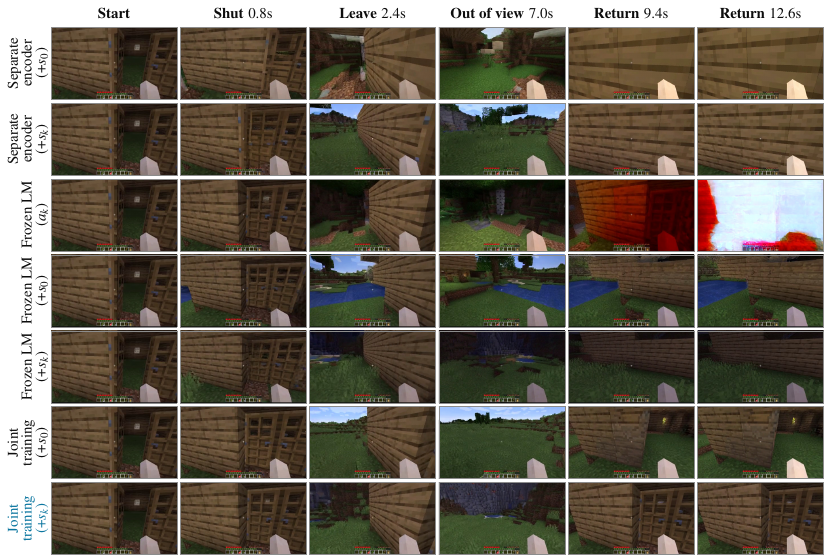}
\caption{\looseness=-1 \textbf{Memory: a door shut on a plank house.}  The player shuts the door of a plank house (Shut), turns away, and turns back.  Our final model, Joint training (+~$s_k$), shows the same wall with the closed door in both Return columns, while the other rows come back to a wall with no door or turn the picture red.  Frames brightened for display.}
\label{fig:supp_qual_door_shut}
\end{figure*}

\begin{figure*}[!ht]
\centering
\includegraphics[width=\linewidth]{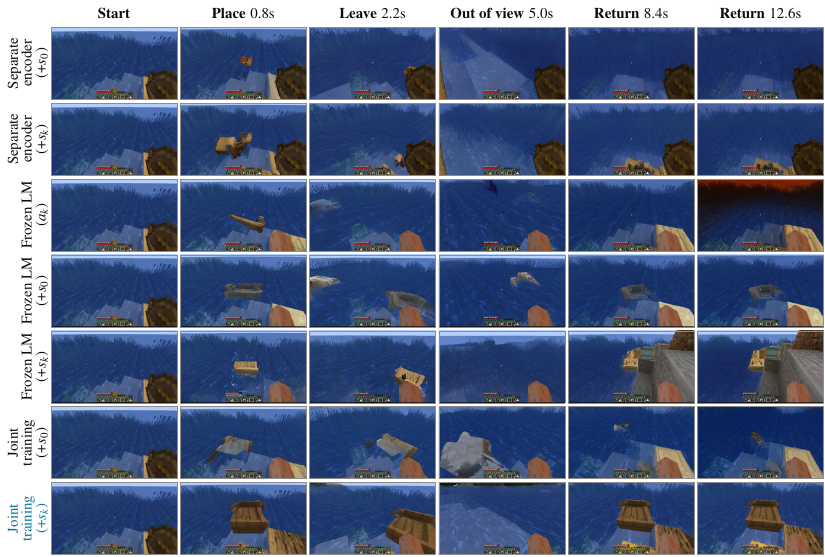}
\caption{\looseness=-1 \textbf{Memory: a boat on open water.}  The player places a boat on the water (Place), turns away, and turns back.  Our final model, Joint training (+~$s_k$), shows the boat at the same spot in both Return columns, while the other rows come back to empty water or a stone wall, or show the boat smeared or shrunk.}
\label{fig:supp_qual_boat}
\end{figure*}

\looseness=-1
Figs.~\ref{fig:supp_qual_diamond_lava}--\ref{fig:supp_qual_boat} show more examples in the layout of Figs.~\ref{fig:rollout_qualitative} and~\ref{fig:block_qualitative}: every row starts from the same frame and receives the same actions, and each column gives the time of its frames.  One of them follows the actions of human play (Fig.~\ref{fig:supp_qual_diamond_lava}), and in the other six the player changes the scene, turns away, and turns back.  The project page shows these rollouts.

\end{document}